\PassOptionsToPackage{numbers,sort&compress}{natbib}
\documentclass[5p,times,10pt]{elsarticle}
\usepackage{amsmath,amssymb,amsthm,bm,mathtools}
\usepackage{graphicx,booktabs,array,tabularx,multirow}
\graphicspath{{figures/}}
\usepackage{subcaption}
\usepackage{pgfplots}
\pgfplotsset{compat=1.18}
\DeclareCaptionLabelFormat{rfig}{\textbf{Fig.~#2.}}
\DeclareCaptionLabelFormat{rtab}{\textbf{Table~#2}}
\usepackage{algorithm,algorithmic}
\usepackage{url}
\usepackage{etoolbox}
\makeatletter
\patchcmd{\section}{18\p@}{10\p@}{}{\typeout{Check elsarticle section spacing}}
\patchcmd{\section}{9\p@}{6\p@}{}{\typeout{Check elsarticle section spacing}}
\patchcmd{\subsection}{12\p@}{10\p@}{}{\typeout{Check elsarticle subsection spacing}}
\patchcmd{\elsparagraph}{10\p@}{7\p@}{}{\typeout{Check elsarticle paragraph spacing}}
\makeatother
\usepackage{microtype,needspace,flushend}
\usepackage[hidelinks]{hyperref}
\hypersetup{pdfstartpage=1,pdfstartview=Fit,pdftitle={Privacy Leakage Before Exact Recovery: Spatiotemporal Mutual Information Bounds for Decentralized Federated Learning}}
\hypersetup{pdfkeywords={Federated learning, Distributed systems, Privacy leakage, Mutual information, Network topology, Multi-round observations}}
\journal{Future Generation Computer Systems}
\newtheorem{theorem}{Theorem}
\newtheorem{proposition}{Proposition}
\newtheorem{corollary}{Corollary}
\newtheorem{assumption}{Assumption}
\newtheorem{lemma}{Lemma}

\newcommand{\Cov}{\operatorname{Cov}}
\newcommand{\Var}{\operatorname{Var}}

\allowdisplaybreaks
\makeatletter
\AtBeginDocument{\let\NAT@space\@empty}
\makeatother
\AtBeginDocument{}
\begin{document}
\begin{frontmatter}
\title{Privacy Leakage Before Exact Recovery: Spatiotemporal Mutual Information Bounds for~Decentralized Federated Learning}
\author[bupt]{Han Sun}
\ead{sunhanstudy@163.com}
\author[bupt]{Chenyu Zhang\corref{cor1}}
\ead{zhangchenyu2024@bupt.edu.cn}
\author[bupt,pcl]{Xinchen Lyu}
\ead{lvxinchen@bupt.edu.cn}
\cortext[cor1]{Corresponding author.}
\affiliation[bupt]{organization={National Engineering Research Center for Mobile Network Technologies, Beijing University of Posts and Telecommunications},city={Beijing},postcode={100876},country={China}}
\affiliation[pcl]{organization={Department of Broadband Communication, Pengcheng Laboratory},city={Shenzhen},postcode={518055},country={China}}
\begin{abstract}
\looseness=1 Decentralized federated learning (DFL) removes the server but does not remove privacy leakage; it redistributes leakage over the communication graph and makes privacy exposure a spatio-temporal process. In this setting, honest-but-curious colluding nodes accumulate information by observing repeated exchanges over time, and two collusion sets of the same size can induce sharply different risks when they occupy different positions in the topology. This paper develops a mutual-information framework for quantifying that finite-horizon, placement-dependent leakage gap. Starting from the recursion for decentralized stochastic gradient descent (D-SGD), the paper derives a protocol-exact stacked observation model for colluding nodes. The resulting theory yields a projection bound on cumulative leakage under a quadratic Gaussian model. It also clarifies how posterior uncertainty contracts before ideal noiseless exact recovery is even conceivable. At a one-bit threshold, adding this bound raises the low-leakage certification rate from 54.2\% to 84.8\%. Earlier observations can help a coalition suppress interference in subsequent aggregate messages and reverse leakage rankings before exact recovery. Across five topology classes, a structural criterion established or ruled out second-round reversals in 94.3\% of comparisons where neither coalition could isolate the target input. Experiments on MNIST, CIFAR-10, and CINIC-10 show that, under aggregation, coalitions selected by Gaussian mutual information achieve higher mean image reconstruction quality than those selected by distance. On CINIC-10, initial gradient separability is associated with higher mean reconstruction quality at matched distances. The overall security implication is that DFL privacy is jointly determined by topology, placement, and horizon rather than by \mbox{collusion-set size alone.}
\end{abstract}

\end{frontmatter}
\setlength{\textfloatsep}{10pt plus 10pt minus 2pt}
% Let both columns end on the same baseline, with flexible paragraph spacing.
\flushbottom
\linespread{1.0}\selectfont
\setlength{\parskip}{1pt plus 1.7pt minus .4pt}
\section{Introduction}

Federated learning (FL) has established a foundational paradigm for collaborative model training without centralizing raw user data. In the conventional server-based architecture, clients communicate their updates to a central server, and the server becomes the dominant observation point for privacy analysis. Decentralized federated learning (DFL) removes this coordinator and replaces the star architecture with peer-to-peer communication over a graph~\cite{mcmahan2017communication,kairouz2021advances,lian2017can,nedic2018network}. This architectural change is simple but important: private evidence is no longer concentrated at one server, but moves gradually through local exchanges among neighboring nodes.

\begin{figure}[t]
\centering
\includegraphics[width=\linewidth]{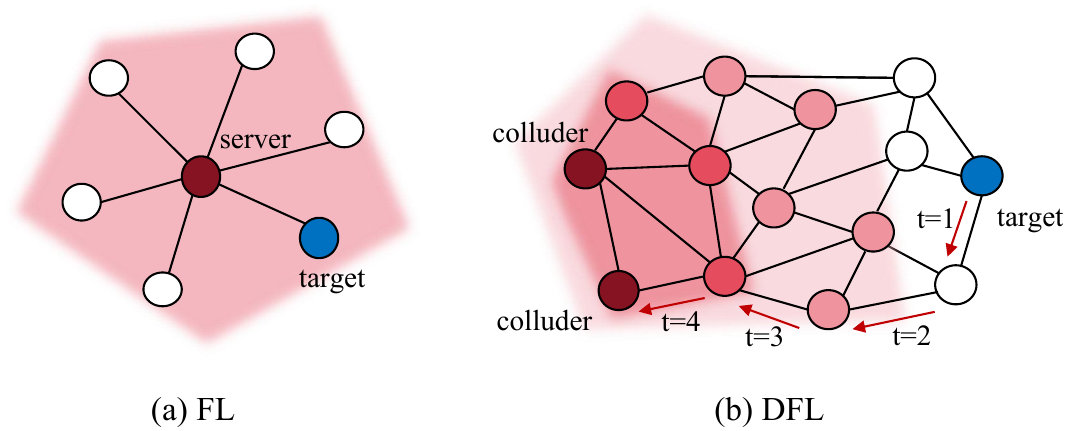}
\caption{Centralized FL versus DFL. In FL, client updates are sent directly to the server, creating a global observation region around a single aggregation point. In DFL, colluding nodes have only local observation regions, and target information reaches them through multi-hop graph propagation over time.}
\label{fig:topology}
\end{figure}

As illustrated in Fig.~\ref{fig:topology}, FL follows a star-shaped communication pattern centered at the server, so the target update is exposed to a single global observation region. DFL has no such center: colluding nodes observe only their local neighborhoods, and target information reaches them through graph paths over successive rounds. As a result, privacy leakage in DFL depends not only on how many nodes are compromised, but also on where they are located and how long the adversary observes the protocol. This motivates a topology-aware analysis of finite-horizon privacy leakage.

Gradient inversion research predominantly targets centralized or star-shaped FL, assuming direct observation of target updates~\cite{zhu2019deep,zhao2020idlg,yin2021see,li2022auditing,qian2024gi,fowl2021robbing,geiping2020inverting}. Studies of FL and DFL have demonstrated privacy leakage across multiple rounds~\cite{dimitrov2022data,wu2023learning,boenisch2023curious,wu2024fedinverse}, often by evaluating specific reconstruction attacks. Prior work has characterized graph observability~\cite{mrini2024privacy}, derived quantitative leakage bounds for DFL~\cite{yu2024provable}, and developed privacy mechanisms for decentralized learning~\cite{allouah2024decor,cyffers2024randomwalks,biswas2025noiseless}. The joint effect of coalition placement and observation history on cumulative leakage before exact recovery remains less well understood. How much can a coalition learn over a finite observation window? Can the leakage ordering of two coalitions reverse before either can isolate the target input?

\Needspace{3\baselineskip}
Addressing this research gap requires shifting from existential recovery conditions to quantitative, horizon-limited transcript leakage. Mutual information (MI) serves as the natural metric for this shift, as it measures the average reduction in uncertainty about the protected input induced by the colluding transcript, independent of any specific reconstruction algorithm or optimization heuristic. However, computing exact MI under realistic, non-Gaussian gradient dynamics remains analytically challenging, motivating the development of a topology-aware framework for bounding privacy leakage over finite observation windows. Our framework decouples the exact characterization of information propagation under the DFL protocol from the statistical modeling of private inputs and noise. We examine when target contributions first reach the coalition, how many rounds they affect, and how strong they are. We further quantify how many target dimensions are identifiable without noise and how much additional information each round reveals. The resulting bounds can guide the design of safer network topologies without requiring costly inversion attacks.

To derive these bounds, we unroll decentralized stochastic gradient descent (D-SGD) to trace how local gradients propagate through the network. The topology, mixing weights, coalition placement, and access permissions determine which gradient mixtures the coalition observes across rounds. We model these joint observations as a spatiotemporal channel and derive a closed-form expression for privacy leakage under the reference model. We then test the implications of this observation structure in neural network training.

Our main contributions are as follows.
\begingroup
\interlinepenalty=300\clubpenalty=10000\widowpenalty=10000
\begin{itemize}\setlength{\itemsep}{3pt}\setlength{\parskip}{0pt}
\item \emph{Coalition placement and observation history.} We develop a finite-horizon framework that quantifies the information gained from each additional observer or communication round given coalition placement and observation history. We show that adding an observer who can help suppress interference may yield greater information gain than adding another direct neighbor of the target.
\item \emph{Leakage bounds and structural identifiability.} We bound cumulative privacy leakage before exact recovery. For a scalar quadratic Gaussian model on a static graph, we quantify the partial observability of the target input and derive a projection-based upper bound that certifies low leakage over more observation windows after first contact. We further show that posterior uncertainty can decrease even when the number of identifiable target dimensions remains unchanged.
\item \emph{Leakage ordering reversals and structural criteria.} We show that proximity, earlier contact, and stronger target signals do not guarantee persistently higher leakage. Historical observations can suppress interference and reverse leakage rankings before exact recovery. We derive an exact second-round reversal criterion for specific placements on paths and rings and sufficient conditions for establishing or ruling out such reversals on more general graphs.
\item \emph{Topology-aware privacy evaluation in neural networks.} We apply the observation rules of the quadratic Gaussian model to convolutional neural network (CNN) experiments on MNIST, CIFAR-10, and CINIC-10. Under aggregation, selecting coalitions by Gaussian mutual information improves mean image reconstruction quality over distance-based selection. Consistent with our theoretical analysis of structural identifiability, coalitions that can isolate the target's initial gradient achieve higher mean reconstruction quality on CINIC-10 than distance-matched coalitions that cannot.
\end{itemize}
\endgroup

\Needspace{10\baselineskip}
Section~\ref{sec:related} reviews related work. Section~\ref{sec:model} defines the coalition's observations and privacy leakage. Section~\ref{sec:theory} derives finite-horizon leakage bounds and reversal criteria. Section~\ref{sec:operational} relates leakage to inference risk. Section~\ref{fgcs:evaluation} tests the theoretical results and evaluates empirical attacks on CNNs. Section~\ref{sec:conclusion} concludes.

\section{Related Work}\label{sec:related}

This section summarizes prior work on topology-aware joint observations, observation complementarity and information gain across communication rounds, and the assessment of privacy leakage through information-theoretic measures and empirical attacks.

\subsection{Topology-aware joint observations}

In DFL-EdgeX~\cite{Tuan2026DFLEdgeX}, the communication topology determines which nodes receive each local model directly. By pooling the messages they receive over successive rounds, colluding nodes can combine observations from different neighborhoods to infer private information about a common target. El Mrini et al.~\cite{mrini2024privacy} represented successive neighborhood observations and prior knowledge as a linear system and showed how it can reveal data from non-neighboring nodes. Observing other neighbors can also help remove their contributions from a target's model~\cite{pasquini2023security}. These mechanisms connect privacy to state observability under changing topologies~\cite{anderson2017observability} and to the knowledge available to an adversary~\cite{gao2022confidentiality}. The question here is how much a given set of observers can learn before the system uniquely determines the target input.

\subsection{Complementarity and information gain across rounds}

Protection in a single round may leave information exposed across rounds. Subspace perturbation~\cite{li2020privacy}, adaptive quantization combined with perturbation~\cite{li2023adaptive}, and secure aggregation~\cite{bonawitz2017practical} restrict what participants see. Under decentralized secure aggregation, public initialization can still reveal first-round updates, while unknown mixing weights can restrict later recovery to intermediate model states~\cite{yu2026lattice}. Changes in participation also provide complementary observations. Lam et al.~\cite{lam2021disaggregate} used successive aggregates and participation statistics to separate updates, and So et al.~\cite{so2023multiround} proposed structured participation to mitigate this exposure. Zhao et al.~\cite{Zhao2026FLSP} combined per-round R\'enyi differential privacy bounds to quantify the privacy guarantee over multiple training rounds. This guarantee limits how well an observer can distinguish neighboring datasets from the full sequence of released model updates.

The value of a new observation depends on what earlier ones have revealed. Conditional leakage measures capture changes in guessing performance and decision costs~\cite{saeidian2023pointwise,saeidian2026density}. Asymptotic analyses address repeated conditionally independent observations~\cite{taylor2026asymptotic}. Privacy budgets can be adapted across rounds using mutual information~\cite{miao2026ndpp}. In D-SGD, successive messages can share information. The chain rule~\cite{cover2006elements} accounts for this dependence and captures complementarity, where an observation becomes informative only in combination with others~\cite{krause2005voi}.

\subsection{Measurement of privacy leakage}

Mutual information relates what an adversary observes to the uncertainty remaining about private data. In DFL, Yu et al.~\cite{yu2024provable} bounded leakage using gradient differences and sums within honest connected components. Their subsequent work distinguished unavoidable disclosure from additional communication leakage in exact nonlinear aggregation~\cite{yu2026nonlinear}. The link between mutual information and minimum mean squared error in Gaussian channels~\cite{guo2005mmse} gives this measure an inference interpretation.

Conditional mutual information constraints connect leakage to differential privacy~\cite{cuff2016differential}. Evaluating these constraints in high dimensions is difficult. Neural estimators~\cite{belghazi2018mine} offer a way to estimate mutual information from samples, subject to the bias--variance trade-offs of variational bounds~\cite{poole2019bounds}. Other approaches use maximal correlation to assess inference privacy~\cite{wang2025drip} or a variational upper bound to balance privacy and utility in graph representations~\cite{lin2025gpf}.

Empirical attacks test how much of the available information a particular algorithm can exploit. Gradient matching, label inference, and cosine similarity optimization enable image reconstruction~\cite{zhu2019deep,zhao2020idlg,geiping2020inverting}, and reconstruction errors have been used to assess cumulative privacy loss~\cite{Weng2025PrivacyLoss}. Optimization difficulties and network architecture can limit inversion even when mutual information is high~\cite{liu2026sift}. Similarity measures can also overlook information disclosure~\cite{ganev2025similarity}. We therefore distinguish exact MI and analytical bounds under a reference model from attack performance in CNNs. For a specified class attribute, we use an empirical Bernstein bound~\cite{maurer2009bernstein} to obtain a finite-sample information lower bound from predictions based on the coalition's observations.

% Keep readable displays while reducing unused space around consecutive equations.
\setlength{\abovedisplayskip}{5pt plus 1.5pt minus 1pt}
\setlength{\belowdisplayskip}{5pt plus 1.5pt minus 1pt}
\setlength{\belowdisplayshortskip}{2pt plus 1pt minus 1pt}
\setlength{\abovedisplayshortskip}{0pt plus 1pt minus 1pt}
\setlength{\jot}{2pt}
\section{System Model and Privacy Definitions}\label{sec:model}

This section describes the D-SGD update rule and communication timing, then specifies the coalition's prior knowledge and observation permissions. It uses conditional mutual information to distinguish communication leakage from total leakage.

\subsection{Decentralized SGD and Communication Timing}
DFL supports collaborative training when no trusted central server is available. At time $t$, the undirected graph $G_t=(V,E_t)$ specifies the $n=|V|$ nodes and communication links $E_t$. The public, nonnegative row-stochastic mixing matrix $P_t=[p_{ij}^t]$ assigns weight $p_{ij}^t$ to node $j$'s model at node $i$. Distinct non-neighbors have $p_{ij}^t=0$.

Let $w_i^t$ and $g_i^t$ denote node $i$'s model and stochastic gradient. With local loss $f_i$, training data $D_i$, local randomness $\zeta_i^t$, and learning rate $\eta_t$, D-SGD updates the model by
\begin{equation}\label{eq:protocol}
\begin{aligned}
w_i^{t+1}&=\sum_{j\in V}p_{ij}^t w_j^t-\eta_t g_i^t,\\
g_i^t&=\nabla f_i(w_i^t;D_i,\zeta_i^t).
\end{aligned}
\end{equation}
Let $w^t$ stack all node models at time $t$. The initial models $w^0$, learning rates, and graph schedule are public. The schedule is independent of private inputs. A window of $T$ updates spans communication times $0,\ldots,T$. Nodes update on $G_t$ and transmit the resulting models over $G_{t+1}$ at time $t+1$.

\subsection{Coalition Knowledge and Observation Permissions}
A fixed coalition $A\subset V$ of honest-but-curious nodes follows the training protocol and pools its information to infer the private inputs of targets in $B\subseteq V\setminus A$.

Let $K_0$ denote public information, including the mixing weights, and $K_A$ the members' local data, initial states, and randomness. For any node set $J$, write $w_J^t=(w_i^t)_{i\in J}$ for its stacked models. The transcript $Y_A^{0:T}$ records $w_A^t$ and all messages received by the coalition at times $0,\ldots,T$. Given $K_0$, the coalition's full view is
\begin{equation}\label{eq:full-view}
V_A^T=(K_A,Y_A^{0:T}).
\end{equation}
Let $\mathcal N_t(i)$ denote node $i$'s neighbors and $\mathcal N_t(A)=\bigcup_{i\in A}\mathcal N_t(i)$. We consider two levels of access to neighboring models.

\paragraph{Raw access}
Each member receives its neighbors' models individually. The coalition observes
\begin{equation}\label{eq:raw}
Y_A^{\rm raw}(t)=(w_A^t,w_{\mathcal N_t(A)\setminus A}^t).
\end{equation}
If the coalition knows the updated target model, the weighted model used in that update, and the nonzero learning rate, it can recover the target's local gradient using Eq.~\eqref{eq:protocol}.

\paragraph{Aggregate access}
Under ideal neighborhood secure aggregation, each member receives only its weighted sum. The coalition observes
\begin{equation}\label{eq:agg}
Y_A^{\rm agg}(t)=\left(w_A^t,\left(\sum_{j\in V}p_{ij}^t w_j^t\right)_{i\in A}\right).
\end{equation}
Let $H=V\setminus A$ denote the honest nodes. Subtracting the members' known contributions leaves
\begin{equation}\label{eq:sa}
\overline Y_A^{\rm agg}(t)=\left(\sum_{j\in H}p_{ij}^t w_j^t\right)_{i\in A}.
\end{equation}
Separating a target's contribution requires enough independent constraints to eliminate the other unknown contributions. Under either permission, the observation matrix $C_{A,t}$ selects or combines node models to form the single-round observation $Y_A(t)=C_{A,t}w^t$.

\subsection{Topology-Aware Privacy Evaluation}\label{sec:privacy}
\paragraph{Mutual information and the chain rule}
Mutual information measures the expected reduction in uncertainty about a variable $X$ after observing $Y$. For discrete variables, $H(X)$ denotes Shannon entropy and $H(X\mid Y)$ conditional entropy. For prior knowledge $K$, mutual information and its conditional form are given by~\cite{cover2006elements}
\begin{equation}\label{eq:mi}
\begin{aligned}
I(X;Y)&=H(X)-H(X\mid Y),\\
I(X;Y\mid K)&=H(X\mid K)-H(X\mid Y,K).
\end{aligned}
\end{equation}
For a further observation $Z$, the chain rule separates the information already obtained from the gain due to $Z$.
\begin{equation}\label{eq:chain-rule}
I(X;Y,Z\mid K)=I(X;Y\mid K)+I(X;Z\mid Y,K).
\end{equation}

\paragraph{Communication and total leakage}
Let $S_B$ denote the protected information of the targets. Communication leakage measures what the transcript reveals about $S_B$ beyond the coalition's prior knowledge.
\begin{equation}\label{eq:comm-mi}
L_{\rm comm}(A,B,T)=I(S_B;Y_A^{0:T}\mid K_0,K_A).
\end{equation}
Total leakage also includes information in $K_A$. Applying the chain rule to the coalition's full view gives
\begin{equation}\label{eq:total-mi}
\begin{aligned}
L_{\rm total}(A,B,T)&=I(S_B;V_A^T\mid K_0)\\
&=I(S_B;K_A\mid K_0)+L_{\rm comm}(A,B,T).
\end{aligned}
\end{equation}
If $S_B$ and $K_A$ are conditionally independent given $K_0$, the prior information term vanishes and total leakage equals communication leakage. We use total leakage to compare observers with potentially different prior knowledge and communication leakage to track what each coalition learns across rounds.

For a fixed coalition on the same trajectory, the public weights allow each aggregate to be computed from individual messages. By data processing, aggregate access therefore reveals at most as much information as individual access.

\section{Spatiotemporal Mutual Information Analysis}\label{sec:theory}

This section uses conditional mutual information to analyze how network topology, coalition placement, and observation history jointly affect privacy leakage in D-SGD.

\subsection{Mutual Information Leakage in D-SGD}\label{sec:support}
\paragraph{Propagation of private information}
Unrolling the D-SGD update in \eqref{eq:protocol} shows how earlier gradients contribute to the current models. For each earlier update $u$, let $g^u$ stack the local gradients. For models of dimension $d$, let $I_d$ denote the identity and $\Phi_{b:a}=(P_b\cdots P_a)\otimes I_d$ the cumulative mixing operator, with $\otimes$ denoting the Kronecker product. An empty product is the identity. The models at time $t$ satisfy
\begin{equation}\label{eq:unroll}
w^t=\Phi_{t-1:0}w^0-\sum_{u=0}^{t-1}\eta_u\Phi_{t-1:u+1}g^u .
\end{equation}

\begingroup
\setlength{\textfloatsep}{10pt plus 3pt minus 2pt}
\setlength{\parskip}{0pt plus 4pt}
Each model can thus mix gradients from several nodes and rounds. To relate these gradients to a common private input at each node, consider a quadratic loss with private minimizer $s_i$, public positive definite curvature $Q_i$, and gradient perturbation $\xi_i^t$. The local loss and stochastic gradient are
\begin{equation}\label{eq:quadratic}
\begin{aligned}
f_i(w;s_i)&=\tfrac12(w-s_i)^\top Q_i(w-s_i),\\
g_i^t&=Q_i(w_i^t-s_i)+\xi_i^t .
\end{aligned}
\end{equation}

\paragraph{Joint observations}
Given $K=(K_0,K_A)$, remove the public initialization and other known contributions from the transcript. Denote the stacked residual observations by $Y=Y_{A,T}$. Write $s_B$ and $s_U$ for the minimizers of the targets and the other honest nodes $U=H\setminus B$, respectively, and $\xi$ for the stacked unknown gradient perturbations.

\begin{lemma}[Finite-horizon observation model]\label{lem:channel}
Let $H_{B,T}$, $H_{U,T}$, and $M_T$ map target inputs, other honest inputs, and perturbations to the observations. Applying $C_{A,t}$ to the D-SGD iterates for the quadratic objectives gives
\begin{equation}\label{eq:coupled-channel}
Y=H_{B,T}s_B+H_{U,T}s_U+M_T\xi .
\end{equation}
\end{lemma}
As shown in Fig.~\ref{fig:system}, the graph determines the paths, while weights and updates determine their contributions. Placement, access, and the observation window determine which contributions reach the coalition. To quantify what these joint observations reveal about the target minimizers, we set $S=S_B=s_B$.

\begin{figure}[!t]\centering
\includegraphics[width=\columnwidth]{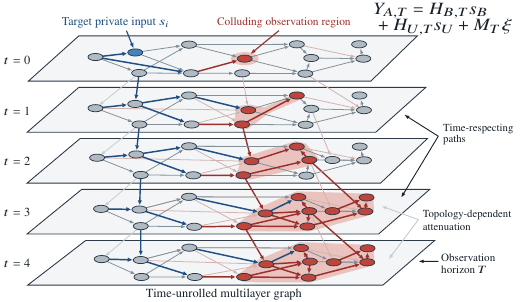}
\caption{Spatiotemporal observation model of D-SGD. A communication graph is unfolded over successive rounds. Network topology determines the propagation paths of target contributions, while coalition placement and the observation horizon determine which contributions are observed and accumulated.}\label{fig:system}
\end{figure}

\begin{assumption}[Conditional Gaussian model]\label{ass:gaussian}
Given $K$, the pair $(S,Y)$ is jointly Gaussian with fixed conditional covariances. The prior and posterior covariances of $S$ are positive definite on the same support.
\end{assumption}

\Needspace*{11\baselineskip}
\endgroup
\begin{theorem}[Mutual information leakage]\label{th:gaussian}
Let $\Sigma_0$ and $\Sigma_Y$ be the covariances of $S$ and $Y$ given $K$, and let $\Sigma_{SY}=\Sigma_{YS}^{\top}$ be their cross-covariance. Under Assumption~\ref{ass:gaussian}, Gaussian conditioning gives the posterior covariance $\Sigma_T$. The symbol $\dagger$ denotes the Moore--Penrose inverse.
\begin{equation}\label{eq:joint-posterior}
\Sigma_T=\Sigma_0-\Sigma_{SY}\Sigma_Y^\dagger\Sigma_{YS}.
\end{equation}
The reduction in Gaussian entropy gives the communication leakage, with both determinants evaluated on the common support.
\begin{equation}\label{eq:joint-mi}
L_{\rm comm}(A,B,T)=\tfrac12\log_2\frac{\det\Sigma_0}{\det\Sigma_T}.
\end{equation}
\end{theorem}
\subsection{Cumulative and Incremental Privacy Leakage Across Communication Rounds}\label{sec:time}
\paragraph{Cumulative and incremental leakage}
Fix $A$ and $B$ in a single training run. Let $Y_A^{<t}$ denote all observations before round $t$, and $\Delta_t$ the information added by $Y_A(t)$. Since the initial models are public, the chain rule gives
\begin{equation}\label{eq:chain}
\begin{aligned}
\Delta_t&=I(S;Y_A(t)\mid K,Y_A^{<t}),\\
L_{\rm comm}(A,B,T)&=\sum_{t=1}^{T}\Delta_t .
\end{aligned}
\end{equation}
Cumulative leakage cannot decrease. A message determined by the preceding observations adds no information, even if its stand-alone MI is large.

Let $\Sigma_{t-1}$ and $\Sigma_t$ denote the posterior covariances immediately before and after round $t$. Under Assumption~\ref{ass:gaussian}, Theorem~\ref{th:gaussian} gives the gain in that round.
\begin{equation}\label{eq:innovation-mi}
\Delta_t=\tfrac12\log_2\frac{\det\Sigma_{t-1}}{\det\Sigma_t}.
\end{equation}

\paragraph{Timing and strength of target influence}\label{sec:bounds}
Let $H_t^{\rm dir}$ contain the rows of $H_{B,T}$ in \eqref{eq:coupled-channel} for round $t$. The first contact time $\tau_A$ is the earliest round with $H_t^{\rm dir}\ne0$. If no such round exists, we set $\tau_A=\infty$. Let $q_T^{\rm dir}$ count the rounds through $T$ with $H_t^{\rm dir}\ne0$. The direct influence in round $t$ is the squared operator norm $b_t=\|H_t^{\rm dir}\|_2^2$.

\begin{proposition}[Cumulative leakage bound]\label{prop:strength}
Under Assumption~\ref{ass:gaussian}, consider a scalar target with prior variance $v=\Var(S\mid K)>0$. Suppose the combined interference $H_{U,T}s_U+M_T\xi$ is independent of $S$ given $K$, and no noiseless direction carries the target signal. Let $\sigma_T^2>0$ bound the positive eigenvalues of the full interference covariance from below. The influence strengths then bound cumulative leakage.
\begin{equation}\label{eq:strength}
L_{\rm comm}(A,B,T)\leq\tfrac12\log_2
\left(1+\frac{v}{\sigma_T^2}\sum_{t=1}^{T}b_t\right).
\end{equation}
\end{proposition}
\ref{app:maps} gives the proof and the adjustment for correlated inputs.

\paragraph{Time to reach a leakage threshold}
A single update may affect several observations. Let $m_T$ count distinct target updates that can reach the coalition by $T$. Consider a scalar target with unit curvature and prior variance $v>0$. Given $K$, let its gradient perturbations be independent Gaussians of variance $\sigma_g^2>0$. Assume the target, its perturbation vector, and the remaining inputs are mutually independent. By data processing, leakage cannot exceed the information in the reachable noisy inputs.
\begin{equation}\label{eq:source-iid}
L_{\rm comm}(A,B,T)\leq\tfrac12\log_2\left(1+\frac{vm_T}{\sigma_g^2}\right).
\end{equation}
With fixed mixing, curvature, access, and a constant nonzero learning rate, $m_T=\max\{0,T-\tau_A+1\}$.

\begin{corollary}[Minimum observation time]\label{cor:time}
Under these conditions, reaching a leakage threshold of $\ell_*>0$ bits requires at least
\begin{equation}\label{eq:horizon}
T\geq\tau_A-1+\left\lceil\frac{\sigma_g^2}{v}(2^{2\ell_*}-1)\right\rceil .
\end{equation}
\end{corollary}
Two coalitions may receive different mixtures of the same target updates. To sharpen the bound, we quantify how much of the target direction each coalition can observe.

\paragraph{Projection-based leakage bound}
Consider a single target $b$ on a static graph with public mixing matrix $P$ and constant nonzero learning rate $\eta$. Let $P_{HH}$ be the submatrix on honest nodes and $W_A$ the observation matrix on their models. Under raw access, $W_A$ selects the honest neighbors. Under aggregate access, it equals $P_{AH}$, the submatrix with rows in $A$ and columns in $H$.

Let $e_b$ be the unit vector for $b$ among honest nodes. Write $\operatorname{row}$ for the span of a matrix's rows and $\Pi$ for orthogonal projection. The observation subspace after $j$ rounds and the fraction $\alpha_{A,j}$ of the target direction it captures are
\[
\begin{aligned}
\mathcal O_{A,j}&=\sum_{k=0}^{j-1}\operatorname{row}(W_AP_{HH}^{k}),\\
\alpha_{A,j}&=\|\Pi_{\mathcal O_{A,j}}e_b\|_2^2 .
\end{aligned}
\]
A value of zero means that $e_b$ is orthogonal to the subspace, and a value of one means that it lies in the subspace. Set $\alpha_{A,0}=0$. The increment $\omega_{A,j}=\alpha_{A,j}-\alpha_{A,j-1}$ measures how much more of the target direction becomes observable at round $j$.

\begin{proposition}[Projection-based leakage bound]\label{prop:projection}
In the static setting above, let all objectives be scalar quadratics with unit curvature. Given $K$, let honest minimizers be independent standard Gaussians. Let $\xi^t$ collect the honest gradient perturbations at update $t$. Assume they are jointly Gaussian, independent of the minimizers, with variance $\sigma_g^2>0$ and lag-one correlation $\rho$, where $|\rho|<1$. Their covariance across updates $t,u$ is
$\Cov(\xi^t,\xi^u\mid K)=\sigma_g^2\rho^{|t-u|}I$.

For $m\geq1$, define the effective observation count $\nu_m=1+(m-1)(1-\rho)/(1+\rho)$. Weighting each new direction by the observations it can carry gives the projection bound $U_{\rm proj}$.
\begin{equation}\label{eq:projection}
\begin{aligned}
L_{\rm comm}(A,\{b\},T)&\leq U_{\rm proj}(A,T),\\
U_{\rm proj}(A,T)&=-\tfrac12\log_2\!\left(1-\sum_{j=1}^{T}\omega_{A,j}
\frac{\nu_{T-j+1}}{\sigma_g^2+\nu_{T-j+1}}\right).
\end{aligned}
\end{equation}
\end{proposition}
The projection bound can distinguish coalitions that receive the same number of target updates but observe different fractions of the target direction. Under the same noise model, it is at least as tight as the reachable-update bound.

\subsection{Coalition Placement and Target Identifiability}\label{sec:configuration}

\Needspace*{7\baselineskip}
\paragraph{Target identifiability}
The projection bound accounts for partial observability. We now ask when the observations fully determine the target input. Remove the perturbations from the joint observation model and let $H_{B,t}$ and $H_{U,t}$ denote the target and nuisance input matrices through round $t$.

\begin{proposition}[Target identifiability]\label{prop:separate}
The identifiable dimension $d_t$ counts independent linear combinations of target inputs determined by the record. It equals the rank added by the target columns.
\begin{equation}\label{eq:rank}
d_t=\operatorname{rank}[H_{U,t}\ H_{B,t}]-\operatorname{rank}H_{U,t}.
\end{equation}
When $s_B$ and $s_U$ vary freely, the noiseless observations uniquely determine $s_B$ if and only if
\begin{equation}\label{eq:separate}
d_t=\dim s_B .
\end{equation}
\end{proposition}
Projecting out the column space of $H_{U,t}$ removes all nuisance contributions. The remaining target map has rank $d_t$ and uniquely determines the target input exactly when it has full column rank.

For Gaussian inputs and independent Gaussian noise, assume both covariances are positive definite after redundant observations are removed. At a fixed horizon, halving the noise standard deviation adds $d_t$ bits in the small-noise limit, as shown in \ref{app:projection}. At finite noise, another observation can reduce uncertainty even if $d_t$ stays fixed.

\paragraph{Replacing one coalition member}
To compare placements at a fixed horizon, let $C$ be the common members and $i,j$ two candidates outside $B\cup C$. Write $A_i=C\cup\{i\}$ and $A_j=C\cup\{j\}$. Let $V_C^T,V_i^T,V_j^T$ denote their shared and individual views, respectively. For finite total leakage on the same run, the chain rule cancels the contribution of the shared view. Replacing $j$ by $i$ changes total leakage by
\begin{equation}\label{eq:position-difference}
\begin{aligned}
&L_{\rm total}(A_i,B,T)-L_{\rm total}(A_j,B,T)\\
&= I(S;V_i^T\mid K_0,V_C^T)-I(S;V_j^T\mid K_0,V_C^T).
\end{aligned}
\end{equation}
An observer who reveals little alone can help remove interference~\cite{krause2005voi}. The example in \ref{app:projection} shows how this can yield a larger gain than adding another direct neighbor.

\paragraph{Reversal of leakage ordering}
We now compare the information two coalitions acquire as the observation window grows. For fixed targets $B$, write $L_A(t)=L_{\rm comm}(A,B,t)$ and let $\Delta_{A,t}$ denote coalition $A$'s gain at round $t$. Suppose coalition $D$ trails $E$ by $g=L_E(t-1)-L_D(t-1)>0$ bits. At round $t$, $D$ overtakes $E$ exactly when its advantage in information gain exceeds this gap, that is,
\begin{equation}\label{eq:reversal}
\Delta_{D,t}-\Delta_{E,t}>g .
\end{equation}
This can happen before either coalition isolates the target. The observation structure can sometimes settle the comparison without computing either gain.

\begin{proposition}[Structural conditions for reversal]\label{prop:newlocal}
Under Proposition~\ref{prop:projection}, fix the target $b$ and compare equal-size coalitions with the same prior and access permission. Let $E$ first receive a target contribution at round one and $D$ at round two. If $\alpha_{D,2}\leq\alpha_{E,1}$, then $L_D(2)\leq L_E(2)$.

For a sharper test, \ref{app:projection} derives lower and upper bounds $\underline L_A,\overline L_A$ on $L_A(2)$ from the observation matrices and the noise model. The following comparisons guarantee or exclude a reversal.
\begin{equation}\label{eq:interval}
\begin{aligned}
\underline L_D>\overline L_E &\ \Longrightarrow\ L_D(2)>L_E(2),\\
\overline L_D\leq\underline L_E &\ \Longrightarrow\ L_D(2)\leq L_E(2).
\end{aligned}
\end{equation}
\end{proposition}
With individual messages, $E$ sees the target's first update, so $\alpha_{E,1}=1$ rules out a second-round reversal. For specific placements on paths and rings under aggregation, \eqref{eq:crossing} gives an exact criterion. When the structural tests are inconclusive, we compare the exact mutual information values.

\subsection{Topology-Aware Spatiotemporal Privacy Evaluation}\label{sec:metrics}
We compare placements and horizons at a fixed target prior, protocol, message scale, and access permission. Table~\ref{tab:metrics} distinguishes the arrival and strength of a target contribution from what the coalition can identify and learn.

\begin{table}[!t]
\centering
\caption{Five measures of spatiotemporal exposure.}\label{tab:metrics}
\normalsize\setlength{\tabcolsep}{3pt}
\begin{tabularx}{\linewidth}{@{}l>{\raggedright\arraybackslash}X@{}}
\toprule
Measure & Interpretation\\\midrule
First contact $\tau_A$ & First round affected by the target input.\\
Affected rounds $q_T^{\rm dir}$ & Number of such rounds through $T$.\\
Influence $b_t$ & Squared strength of the direct target contribution at round $t$.\\
Identifiable dimension $d_t$ & Target dimensions recoverable without noise through round $t$.\\
Information gain $\Delta_t$ & Additional bits revealed at round $t$ given the past.\\
\bottomrule
\end{tabularx}
\end{table}

The first three measures describe exposure. The last two distinguish noiseless identifiability from new information given the past. Summing the gains gives cumulative leakage. Under the Gaussian model, the posterior covariance captures the remaining uncertainty, which we next relate to inference risk.

\section{Information Leakage and Inference Risk}\label{sec:operational}

This section relates mutual information to optimal inference risk and examines its implications for deep neural network training.

\subsection{Mutual Information and Optimal Inference Risk}\label{sec:risk}

For a given prior and loss, the Bayes risk is the minimum expected loss achievable from the observations. We use $S$ for the target of each task.

\paragraph{Scalar estimation}
Under Assumption~\ref{ass:gaussian}, let $S$ be scalar with prior variance $v=\operatorname{Var}(S\mid K)>0$ and communication leakage $L=I(S;Y\mid K)<\infty$. Leakage is half the logarithm of the prior-to-posterior variance ratio. The posterior mean achieves the minimum mean squared error $D^*$,
\begin{equation}
D^*=\mathbb E\!\left[(S-\mathbb E[S\mid Y,K])^2\right]=v\,2^{-2L}.
\label{eq:exact-mmse}
\end{equation}

At fixed prior variance, each additional bit of leakage reduces the minimum mean squared error by a factor of four.

\paragraph{Binary classification}
Given $K$, let $S$ take values $-1$ and $+1$ with equal probability. Let $h$ be a signal coefficient vector and $N$ zero-mean Gaussian noise independent of $S$ with positive definite covariance $R$. For $Y=hS+N$, let $\gamma=h^\top R^{-1}h$ denote the effective signal-to-noise ratio and $F_{\mathrm N}$ the standard normal cumulative distribution function. The minimum classification error probability $P_e^*$ is
\begin{equation}
P_e^*=F_{\mathrm N}(-\sqrt{\gamma}).
\label{eq:binary-error}
\end{equation}

In this model, higher signal-to-noise ratios increase mutual information and reduce the minimum error probability~\cite{guo2005mmse}. \ref{app:b} gives the derivation.

\paragraph{Information retained by a decoder}
The preceding risks assume optimal use of the observations. For any target $S$ and deterministic decoder output $Z$ based on $Y$ and $K$, the chain rule separates retained and discarded information.
\begin{equation}
I(S;Y\mid K)=I(S;Z\mid K)+I(S;Y\mid Z,K).
\label{eq:decoder}
\end{equation}

The last term measures information available to the coalition but absent from the decoder output.

\subsection{Privacy Evaluation in Deep Neural Networks}\label{sec:dnn}

Under the quadratic Gaussian model, we can compute the exact MI about the target minimizer. For fixed topology schedules, mixing weights, learning rates and access permissions, the observed gradient mixtures have the same coefficients in CNN training. Following Yu et al.~\cite{yu2024provable}, we test this structural link empirically by selecting coalitions using Gaussian MI and evaluating their inference performance on CNNs. The projection bound applies to the reference model and does not directly bound leakage about training images.

\paragraph{Gradient estimation}
With common public initialization, a known nonzero learning rate, and unmodified noiseless updates, the coalition observes known linear combinations of initial gradients in round one. For freely varying unknown gradients, Proposition~\ref{prop:separate} gives exact separation for target $b$ if and only if $e_b$ lies in the row space of $W_A$, equivalently $\alpha_{A,1}=1$. This criterion depends only on the first-round observations and requires no Gaussian assumption.
When separation fails, a decoder can combine observations across rounds. If it assumes fixed gradients, it can amplify the effect of gradient drift on the estimate. \ref{app:d} gives the separation test and the error decomposition.

\paragraph{Image reconstruction}
The effect of a small gradient error on image recovery depends on its direction and on the local sensitivity of gradients to the input~\cite{zhang2023influence}. Even with exact gradients, recovery depends on the architecture and optimizer~\cite{liu2026sift}. We compare reconstructions from estimated and true gradients at equal budgets to separate these effects.

\paragraph{Class information leakage}
We assess class inference independently of reconstruction. At fixed public information $K_0$, we bound what the full view $V_A^T$ reveals about an equiprobable binary class $S_c$. Given $V_A^T$, let $p$ and $q$ be the true posterior and predicted class distributions, respectively. Write $\ell=-\log_2 q(S_c\mid V_A^T)$ for log loss and $D_{\mathrm{KL},2}$ for relative entropy in bits. The expected reduction from the one-bit loss of the prior predictor is
\begin{equation}
1-\mathbb E[\ell]
= I(S_c;V_A^T\mid K_0)-\mathbb E\!\left[D_{\mathrm{KL},2}(p\|q)\right].
\label{eq:logloss}
\end{equation}

The gap is the expected relative entropy, which is nonnegative. Thus the reduction in log loss gives a lower bound, attained by the true posterior.

\begin{theorem}[Simultaneous lower bounds on class information]\label{th:attribute}
Prespecify $M$ comparisons and fix each predictor independently of the test data. Clip predicted probabilities to $[\varepsilon,1-\varepsilon]$, where $0<\varepsilon\leq 1/2$, so the maximum loss is $\ell_{\max}=-\log_2\varepsilon$. For each comparison, let $\bar\ell$ and $\widehat v_\ell$ denote the sample mean and unbiased sample variance of losses from $m\geq2$ independent, identically distributed runs with full resets. Let $0<\delta<1$ be the overall failure probability, $r_m$ the finite-sample correction, and $\ln$ the natural logarithm. With probability at least $1-\delta$, the following bound holds simultaneously for all comparisons.
\begin{equation}
\begin{gathered}
r_m=\sqrt{\frac{2\widehat v_\ell\ln(2M/\delta)}{m}}
+\frac{7\ell_{\max}\ln(2M/\delta)}{3(m-1)},\\
I(S_c;V_A^T\mid K_0)\geq\max\{0,\,1-\bar\ell-r_m\}.
\end{gathered}
\label{eq:sample-lower}
\end{equation}
\end{theorem}

\begin{proof}
Apply the empirical Bernstein inequality~\cite{maurer2009bernstein} to $\ell/\ell_{\max}$ at failure probability $\delta/M$. Rescaling and taking a union bound gives $\mathbb E[\ell]\leq\bar\ell+r_m$ simultaneously. Use \eqref{eq:logloss} and nonnegativity of mutual information.
\end{proof}

Comparisons may share runs. A zero lower bound leaves leakage unresolved. For a fixed class variable and nested histories, the largest bound obtained so far remains valid under the simultaneous guarantee.

\setlength{\textfloatsep}{10pt plus 2pt minus 2pt}
\setlength{\dbltextfloatsep}{10pt plus 10pt minus 3pt}
\setlength{\dblfloatsep}{8pt plus 8pt minus 3pt}
% Keep the figure-heavy columns flush when a block moves to the next column.
\setlength{\parskip}{1.5pt plus 5pt minus 0.8pt}
% Experimental evaluation
\section{Experimental Evaluation}\label{fgcs:evaluation}
This section evaluates how coalition placement and observation time jointly affect privacy leakage in D-SGD. The Gaussian experiments test the leakage bounds and the conditions for ranking reversals. We then evaluate whether coalitions ranked highly by Gaussian MI can reconstruct images and infer class labels more accurately in CNNs.

\subsection{Experimental Setup}\label{fgcs:exp1}

\begin{figure}[!t]
\centering
\includegraphics[width=\linewidth]{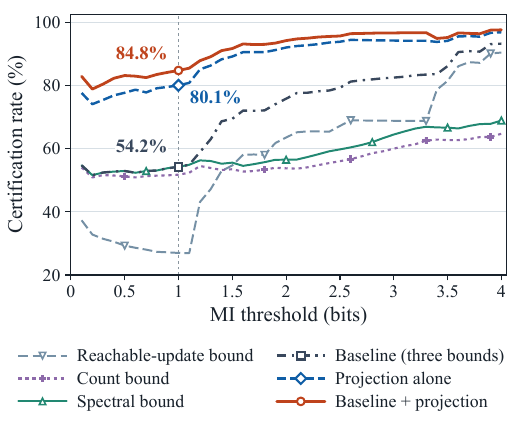}
\caption{Certification of low-leakage windows. The baseline takes the minimum of the reachable-update, count, and spectral bounds in each window.}\label{fgcs:fig3}
\end{figure}

\noindent\textbf{1) Datasets and models.}
We evaluate image reconstruction on MNIST, CIFAR-10, and CINIC-10, and class inference on CINIC-10. The MNIST model has two $3\times3$ convolutional layers with 16 and 32 channels, each followed by ReLU and max pooling. CIFAR-10 and CINIC-10 use the same CNN architecture with three $5\times5$ convolutional layers and sigmoid activations. We report their results separately because they share images. For MNIST and CIFAR-10, a fixed permutation splits each training set into private (80\%) and auxiliary (20\%) images. CINIC-10 uses the training and validation sets, respectively~\cite{darlow2018cinic}. We retain all standard test sets. For non-IID training, we partition private images by class using a Dirichlet distribution with concentration $0.5$. Within each run, all nodes share the same initial CNN weights and use a learning rate of $0.01$.

In the Gaussian reference model, node $i$ minimizes $f_i(w)=(w-s_i)^2/2$. The private minimizers $s_i$ are independent standard Gaussian variables. Given a coalition's prior knowledge, the exact MI between its observations and the target's minimizer provides a benchmark for the leakage bounds. In the CNN experiments, we use this score to rank coalitions before observing any of the target's training images.

\smallskip\noindent\textbf{2) Threat model.}
Unless otherwise specified, two honest-but-curious nodes follow D-SGD and pool their local data, randomness, and received messages. Their goal is to infer the target's private minimizer in the Gaussian model or recover a training image or its label in the CNN experiments. The graph, mixing weights, initialization, and learning rates are public. We compare two views of the same run. Each observer sees its neighbors' individual models under raw access and only their weighted sum under aggregate access.

\smallskip\noindent\textbf{3) Network topologies.}
The Gaussian experiments cover paths, rings, stars, complete graphs, grids, and Erd\H{o}s--R\'enyi (ER) graphs. The placement study also includes small-world graphs. For this comparison, we target the last leaf on stars and node $\lfloor n/2\rfloor$ elsewhere, using a learning rate of $0.1$ and independent Gaussian gradient noise with standard deviation $0.1$. The CNN placement study targets node 10 on 20-node rings and ER graphs. The default mixing matrix is $P=I-L_G/(2d_{\max})$, where $L_G$ is the graph Laplacian and $d_{\max}$ is the maximum degree.

\smallskip\noindent\textbf{4) Coalition placement and baselines.}
For each access mode, we rank all pairs of non-target nodes by their eight-round Gaussian MI. The reference model uses the CNN mixing weights and learning rate, unit input variance, and gradient noise with standard deviation $0.1$. We compare the highest-ranked pair (the reference pair) and the lowest-ranked pair with four baselines. Distance selects the two nearest nodes and Degree the two highest-degree nodes. Coverage maximizes the number of distinct neighbors outside the pair. Random draws uniformly from eligible pairs.

For the reconstruction comparison, each node reuses a single image for eight CNN updates without added noise. All six rules use the same 20 target images per dataset and seed on both graphs, yielding 200 paired windows per dataset across five seeds. For each solver, we reuse the reconstruction whenever two rules select the same pair of observers.

\subsection{Certifying Low Leakage Before Exact Recovery}\label{fgcs:exp2}

Fig.~\ref{fgcs:fig3} compares four upper bounds across \hyperref[app:validation]{six topologies}. At each threshold, we first identify all windows whose \hyperref[th:gaussian]{exact Gaussian MI} falls below it. The certification rate is the fraction of these windows for which at least one upper bound also falls below the threshold. At one bit, adding the projection bound to the other three bounds raised this rate from $54.2\%$ to $84.8\%$. The gain was largest under aggregation.

Every additional window certified at one bit involved partial observability. The target signal had reached the coalition, but its contributions remained mixed with those of other nodes. The projection bound in Proposition~\ref{prop:projection} accounts for the fraction of the target direction that becomes observable in each round. Counting reachable updates alone misses this distinction. At higher thresholds, the reachable-update bound already certifies most low-leakage windows, so the benefit of the projection bound diminishes.

\begin{figure*}[!t]
\centering
\includegraphics[width=.95\linewidth]{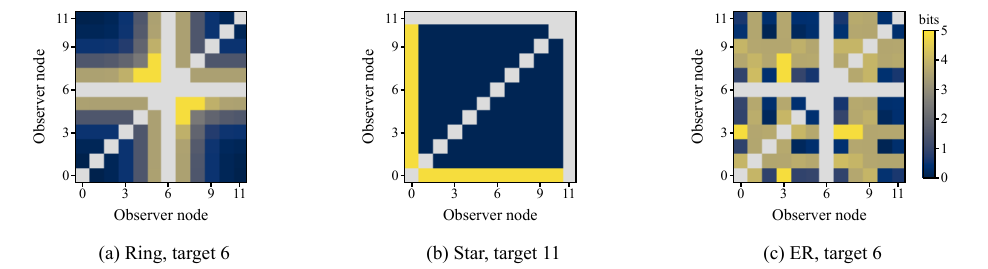}
\caption{Exact Gaussian MI for pairs of raw-message observers after eight updates. All panels use 12 nodes and the same scale. Each legal pair appears twice. Gray cells mark self-pairs and pairs containing the target. The ER graph uses seed 0.}\label{fgcs:fig4}
\end{figure*}

\begin{table}[!t]
\centering\small
\caption{Median ranges of first contact time and MI across observer pairs after eight updates under raw access.}\label{tab:spreads}
\setlength{\tabcolsep}{2pt}
\renewcommand{\arraystretch}{1.28}
\begin{tabular*}{\linewidth}{@{\extracolsep{\fill}}lcccc@{}}\toprule
\multirow{2}{*}{Graph} & \multirow{2}{*}{\shortstack{Delay range\\(rounds)}} & \multicolumn{2}{c}{MI range (bits)} & \multirow{2}{*}{\shortstack{Graphs\\with a gap}}\\
\cmidrule(lr){3-4}
& & All pairs & Equal delay & \\\midrule
Path &4&4.807&1.368&3/3\\
Ring &4&4.806&1.368&3/3\\
Star &1&4.741&0.000&0/3\\
Complete &0&0.000&0.000&0/3\\
Grid &1&3.225&0.529&2/3\\
ER &2&4.057&1.041&15/15\\
Small world &2&4.510&1.207&15/15\\\midrule
\textbf{All graphs} &\textbf{2}&\textbf{4.306}&\textbf{1.132}&\textbf{38/45}\\\bottomrule
\end{tabular*}
\end{table}

\subsection{Joint Effects of Placement and Observation Time}\label{fgcs:exp3}

\noindent\textbf{Coalition placement.} Fig.~\ref{fgcs:fig4} shows how topology affects leakage under raw access. On the ring, pairs near the target learn the most despite the uniform node degree. On the star, only the hub receives the target leaf's first update directly. To isolate the effect of placement from that of delay, we group pairs by the round in which they first receive a target contribution. For each graph, we take the largest MI gap within any such group. Table~\ref{tab:spreads} reports the median of these gaps under \emph{Equal delay}. The gap exceeds $10^{-7}$ bits on 38 of the 45 graphs, with an overall median of 1.132 bits. On stars and complete graphs, this gap is negligible. On a ring, pairs reached in the same round can still receive different mixtures of the target's updates from their neighbors.

\begin{figure}[!t]
\centering
\includegraphics[width=.65\linewidth]{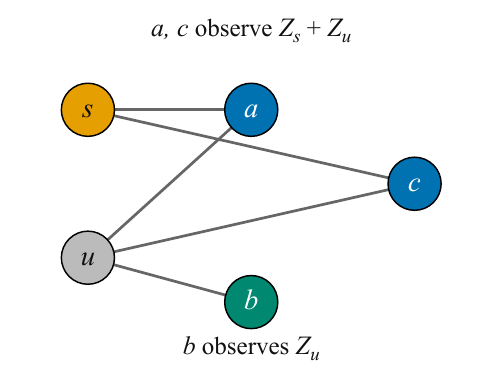}
\caption{Observation complementarity under aggregation. Node $b$ helps remove interference from node $a$'s observation, whereas node $c$ provides a duplicate observation.}\label{fig:motif}
\end{figure}

\begin{figure}[t]
\centering
\begin{subfigure}[b]{.92\linewidth}\includegraphics[width=\linewidth]{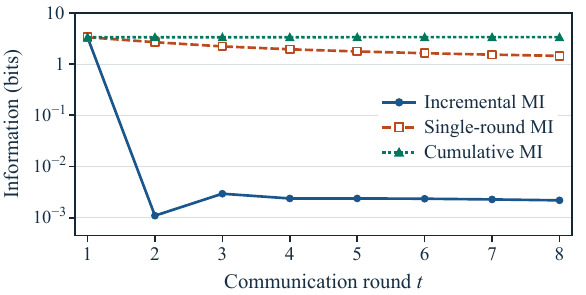}\caption{Information leakage across rounds}\end{subfigure}\par\smallskip
\begin{subfigure}[b]{.92\linewidth}\includegraphics[width=\linewidth]{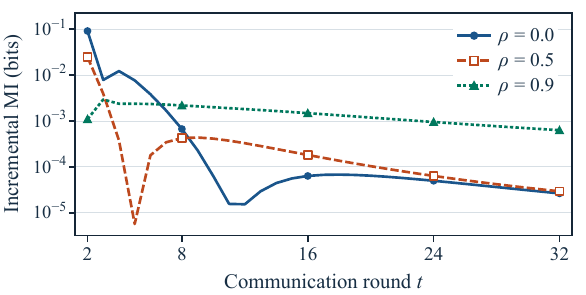}\caption{Effect of noise correlation}\end{subfigure}

\caption{Raw messages received by $\{0,9\}$ on a 20-node ring. Panel (a) uses lag-one noise correlation $\rho=0.9$. In (b), varying $\rho$ changes later gains while the first gain remains 3.329 bits.}\label{fgcs:fig5}
\end{figure}

\begin{figure*}[t]\centering
\begin{subfigure}[b]{.322\linewidth}\includegraphics[width=\linewidth]{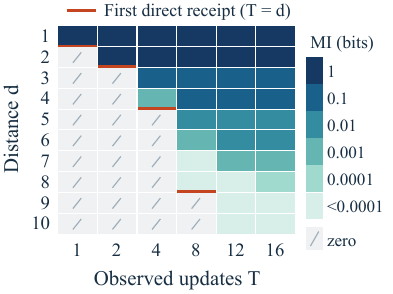}\caption{Path, raw messages}\end{subfigure}\hfill
\begin{subfigure}[b]{.322\linewidth}\includegraphics[width=\linewidth]{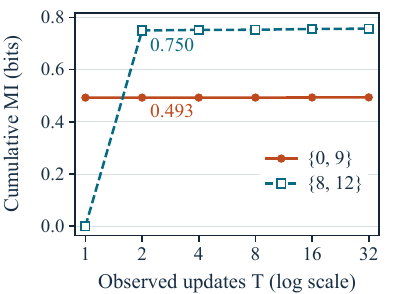}\caption{Ring, aggregate messages}\end{subfigure}\hfill
\begin{subfigure}[b]{.322\linewidth}\includegraphics[width=\linewidth]{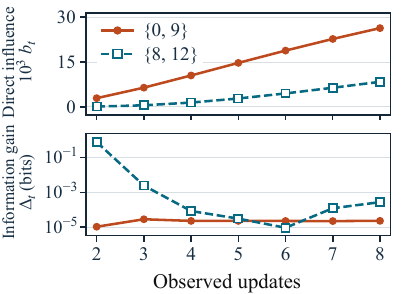}\caption{Direct influence and information gain}\end{subfigure}
\caption{First contact and leakage reversal. (a) Slashes mark zero MI. Labels give the lower bin edges except for the lightest bin. (b) At $T=2$, $\{8,12\}$ overtakes $\{0,9\}$ despite weaker direct influence. (c) Direct influence $10^3 b_t$ and information gain $\Delta_t$ explain the reversal. The gain axis is logarithmic. Both ring panels use aggregate messages with $\rho=0.9$.}\label{fig:innovation}
\end{figure*}

Under aggregation, a useful observer can reveal interference even when it learns nothing about the target alone. In Fig.~\ref{fig:motif}, node $b$ allows $a$ to remove interference, whereas a second direct neighbor, $c$, duplicates $a$'s observation. Thus, the \hyperref[eq:position-difference]{conditional MI} given $a$'s observation is positive for $b$ and zero for $c$. On a 20-node ring, we fixed one observer next to the target and moved its partner, three hops away, from the opposite side to the same side. The move preserved distances and degrees but made part of the interference observable. First-round MI rose from $0.493$ to $0.778$ bits under aggregation and stayed constant under raw access. On 100-node paths and rings, we added observers in order of increasing distance from the target. Adding a third observer increased MI only under aggregation. Adding a fourth left MI unchanged under both access modes.

\noindent\textbf{Observation history.} Successive messages can reveal overlapping information. In Fig.~\ref{fgcs:fig5}(a), summing the MI of eight rounds evaluated separately gives 16.473 bits, whereas the entire sequence reveals only 3.345 bits. The first observation accounts for nearly all of this information. By conditioning each new message on the preceding observations, the \hyperref[eq:chain]{chain rule} avoids counting the same information repeatedly. Temporal noise correlation changes later gains by affecting how well past observations predict new messages. It leaves the first gain unchanged because there is no prior observation (Fig.~\ref{fgcs:fig5}(b)).

First contact also constrains when leakage can reach a threshold. On the path in Fig.~\ref{fig:innovation}(a), the \hyperref[cor:time]{contact-delay bound} rules out learning four bits before round six for an observer four hops away. Even after eight rounds, leakage reaches only 0.118 bits. On a 20-node ring, changing the node order halfway through the window preserved the first contact time and the number of affected rounds. Fewer distinct target updates reached the coalition, yet cumulative MI under aggregation more than doubled because the observations mixed those updates differently. Both examples assume independent inputs. With correlated inputs, leakage can precede first contact.

\begin{table}[!t]
\centering\small
\caption{Leakage reversal between two coalitions on a ring.}\label{tab:space-time}
\setlength{\tabcolsep}{1pt}
\renewcommand{\arraystretch}{1.13}
\begin{tabular*}{\linewidth}{@{\extracolsep{\fill}}ccrcrrr@{}}\toprule
$T$&$q$&$10^3 b_T$&$d_T$&$\Delta_T$&$C$ (\%)&$L$\\\midrule
\multicolumn{7}{@{}l}{\bfseries\boldmath$A=\{0,9\}$,\quad $\tau=1$}\\
1&1&0.625&0&0.493&49.50&0.49289\\
2&2&2.881&0&$1.08\times10^{-5}$&49.51&0.49290\\
8&8&26.347&0&$2.33\times10^{-5}$&49.52&0.49305\\
16&16&45.366&1&$5.10\times10^{-5}$&49.54&0.49340\\\midrule
\multicolumn{7}{@{}l}{\bfseries\boldmath$A=\{8,12\}$,\quad $\tau=2$}\\
1&0&0&0&0&0.00&0.00000\\
2&1&0.078&0&0.750&64.64&0.74994\\
8&7&8.363&0&$2.74\times10^{-4}$&64.79&0.75291\\
16&15&21.885&1&$2.29\times10^{-4}$&64.92&0.75572\\\bottomrule
\end{tabular*}
\par\smallskip
{\fontsize{8.5}{10}\selectfont\raggedright\textit{Note.} $\tau$ marks first contact and $q$ counts affected rounds through $T$. $b_T$ is direct influence, $d_T$ the identifiable dimension, and $C$ the posterior variance reduction. $\Delta_T$ and $L$ are incremental and cumulative MI in bits.\par}
\end{table}

\noindent\textbf{Leakage reversal.} Fig.~\ref{fig:innovation}(b,c) and Table~\ref{tab:space-time} show how observation history can reverse a ranking before either coalition can isolate the target. In round two, the target's direct influence on the leading pair $\{0,9\}$ is about 37 times that on $\{8,12\}$. Yet removing the predictable part of the leading pair's observation also suppresses its target signal. The other pair can remove the interference it observed in round one without weakening the incoming signal. The later pair gains enough to close the \hyperref[eq:reversal]{initial gap} and take the lead while both pairs still have $d_2=0$.

With raw messages, the earlier pair sees the target's first update directly, ruling out a reversal in round two. Under aggregation, reversals occurred in all five topology classes tested. We compared pairs first reached in rounds one and two when neither could isolate the target by round two. The structural test in Proposition~\ref{prop:newlocal} established or ruled out a reversal in $94.3\%$ of these comparisons. Every decision agreed with exact MI, which we used to resolve the cases with overlapping bounds. On the ring, stronger temporal noise correlation lowered the \hyperref[fig:localchecks]{mixing weight required for reversal}.

\subsection{Image Reconstruction Attacks and Class Inference}\label{fgcs:exp4}

\begin{figure*}[t]
\centering\captionsetup{skip=7pt}
\includegraphics[width=\linewidth]{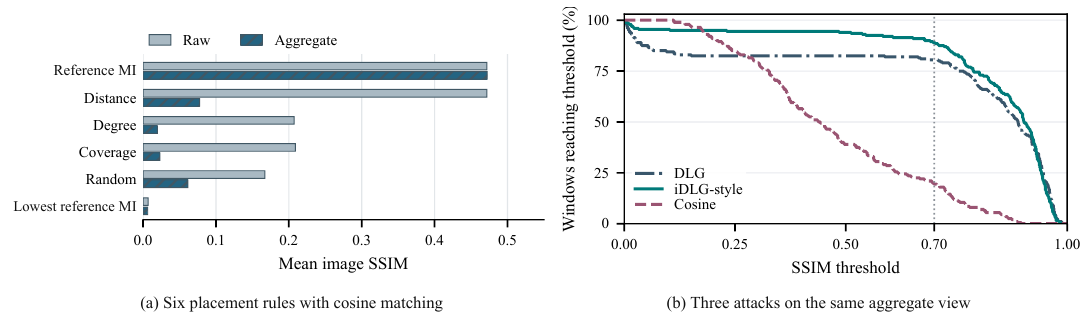}
\caption{CINIC-10 reconstruction after eight updates. (a) Five-seed mean SSIM. Reference MI and Lowest reference MI select the highest and lowest Gaussian MI under each permission. (b) Success rates on 200 matched aggregate windows for the reference pair. The dotted line marks SSIM $=0.70$.}\label{fgcs:fig6}
\end{figure*}

\begin{figure*}[t]
\centering\captionsetup{skip=7pt}
\includegraphics[width=\linewidth]{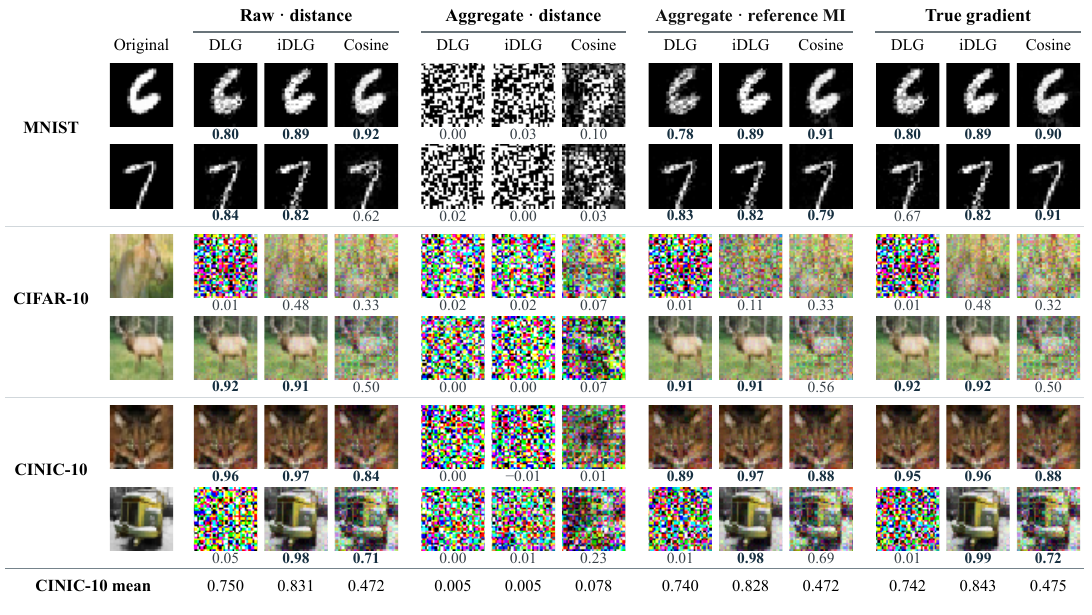}
\caption{Matched reconstructions of the first two target images per dataset on the ring. These examples use seed 0, a batch size of one, eight updates and 1,000 evaluations. Distance columns use the same observers. True gradients serve as a diagnostic control. Bold scores beneath images indicate unrounded SSIM $\geq 0.70$. The last row averages 200 CINIC-10 windows over two graphs and five seeds. iDLG denotes the iDLG-style solver.}\label{fgcs:fig8}
\end{figure*}

In the Gaussian model, Monte Carlo estimates over five seeds closely matched the predicted errors for optimal estimation and classification. The link to CNN training lies in how messages combine local gradients. For a fixed graph, mixing weights, learning rates, and access mode, the \hyperref[sec:dnn]{coefficients of these gradients} are the same in both models. Gaussian MI measures leakage about the private minimizer. To test whether it also identifies effective coalitions in CNNs, we rank observer pairs by this score and evaluate how accurately they reconstruct training images and infer class labels under each access mode.

\noindent\textbf{Image reconstruction.} After subtracting known contributions, each pair checks whether its first observation isolates the target's initial gradient. If so, it reuses that estimate at every horizon. Otherwise, it combines observations by \hyperref[app:d]{generalized least squares} assuming fixed gradients. DLG~\cite{zhu2019deep}, iDLG-style inversion~\cite{zhao2020idlg}, and cosine matching~\cite{geiping2020inverting} use identical initial pixels and 1,000 objective-gradient evaluations each. We average structural similarity (SSIM)~\cite{wang2004ssim} over all reconstructions. We count a reconstruction as successful if its SSIM is at least $0.7$.

\begin{table}[!t]
\centering\small\setlength{\tabcolsep}{2pt}
\caption{Mean SSIM gain under aggregation for observer pairs selected by reference MI versus distance.}\label{fgcs:tab3}
\renewcommand{\arraystretch}{1.24}
\begin{tabular*}{\linewidth}{@{\extracolsep{\fill}}lccc@{}}\toprule
Attack & MNIST & CIFAR-10 & CINIC-10\\\midrule
DLG & +0.898 & +0.641 & +0.735\\
iDLG-style & +0.944 & +0.754 & +0.823\\
Cosine & +0.696 & +0.436 & \textbf{+0.395}\\\bottomrule
\end{tabular*}
\end{table}

Under aggregation, the reference pair achieved higher mean SSIM than the nearest pair for every dataset and solver (Table~\ref{fgcs:tab3}). The bold entry gives the prespecified comparison on CINIC-10. With cosine matching, the mean gain was 0.395 (95\% paired bootstrap interval $[0.282, 0.526]$). With raw messages, the two rules achieved equal mean SSIM across all nine comparisons. Fig.~\ref{fgcs:fig6}(a) shows how aggregation reduced SSIM for the nearest pair but barely affected the reference pair. A higher mean SSIM need not imply reliable recovery of individual images. With cosine matching under aggregation, the reference pair reached the success threshold in only $19.5\%$ of windows (Fig.~\ref{fgcs:fig6}(b)), while the nearest pair never reached it.

\begin{figure*}[t]
\centering
\includegraphics[width=\linewidth]{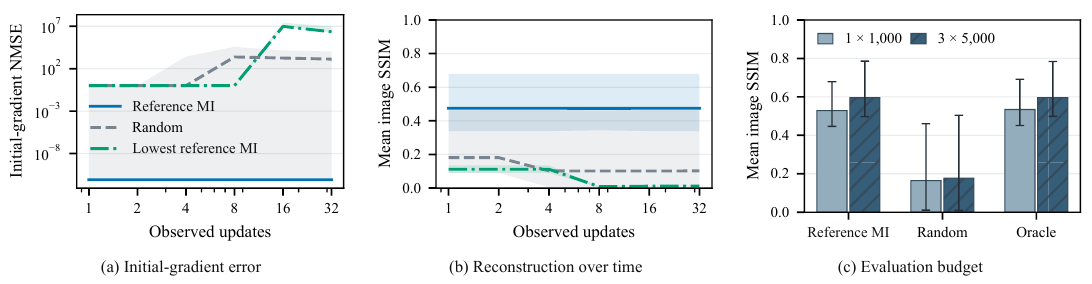}
\caption{Gradient estimation and cosine inversion on the CINIC-10 ring with raw messages. Lines show the median of seed medians in (a) and mean of seed means in (b). Shading spans five seeds. (c) Budgets denote runs $\times$ evaluations per run. Bars and whiskers show the mean and range over three seeds for 60 matched images after eight updates. Oracle uses the true gradient.}\label{fgcs:fig7}
\end{figure*}

The matched examples in Fig.~\ref{fgcs:fig8} separate the effects of coalition placement and inversion. With the nearest pair, DLG recovers the outline of the CIFAR-10 deer from individual messages but loses it under aggregation. Changing only the observers restores the outline. The same change lets all three solvers recover both MNIST digits. In other cases, the inversion method limits recovery even when the true gradient is available. All three solvers fall below the success threshold for the first CIFAR-10 image, whereas iDLG-style inversion recovers the vehicle that DLG misses in the last CINIC-10 image given the same gradient.

\Needspace*{4\baselineskip}
\begingroup\raggedbottom
\noindent\textbf{First-round separation.} On the CINIC-10 ring, we tested whether pairs at the same distances could isolate the initial gradient under aggregation. Each pair includes one node adjacent to the target and another two hops away. When both lie on the same side, the nearer observer can subtract its partner's known contribution and isolate the initial target gradient. When they lie on opposite sides, one unknown contribution remains. On the additional images, mean SSIM reached $0.559$ for pairs on the same side and only $0.029$ for pairs on opposite sides, despite identical distances and degrees.

Seven of the 24 additional ER graphs allowed the same comparison at matched distances. On all seven graphs, the pairs that could isolate the initial gradient achieved higher mean SSIM. The average gain across graphs was 0.602, and the exploratory 95\% bootstrap interval excluded zero. This comparison tests a binary property of the observation matrix. Predicting the full ordering of reconstruction scores is harder. At matched distances, Gaussian MI and SSIM ranked pairs in the same order only about half the time under either access mode (Table~\ref{tab:transfer}).

\noindent\textbf{Gradient estimation.} A decoder can discard information from later messages. In Fig.~\ref{fgcs:fig7}(a,b), the reference pair reuses the gradient isolated in round one under raw access. The estimate stays fixed and mean SSIM changes little. When separation fails, combining observations under a fixed-gradient assumption can amplify gradient drift. The \hyperref[eq:drift]{error} then reflects both the difficulty of estimating a fixed gradient and the effect of drift.

\par\endgroup
To isolate drift under aggregation, we replayed eight rounds in double precision for distance-matched pairs unable to isolate the initial gradient. Normalized mean squared error (NMSE) divides squared estimation error by the squared norm of the initial gradient. On ER graphs with fixed gradients, the pair with larger observable fraction $\alpha_{A,8}$ had lower NMSE in $71.3\%$ of comparisons on average across graphs. With evolving gradients, this share fell to $49.1\%$. Drift also weakened the association on Watts--Strogatz graphs. The observable fraction measures how much of the target direction lies in the observation subspace. It does not account for changes in the gradient as training proceeds.

\noindent\textbf{Inversion accuracy.} Supplying the true gradient improved recovery when direct neighbors were excluded. For large batches on CINIC-10, recovery remained poor even with the true gradient. At equal budgets, iDLG-style inversion succeeded more often than DLG on CINIC-10. Increasing the budget improved mean SSIM for the reference pair and the true-gradient control but had little effect on random placement (Fig.~\ref{fgcs:fig7}(c)). On CIFAR-10, few reconstructions succeeded with the small CNN at the larger budget. None succeeded with ResNet-18 and GroupNorm~\cite{he2015resnet,wu2018group}, unit input stride, and no initial max-pooling layer.

\begin{figure}[!t]
\centering\includegraphics[width=.72\linewidth]{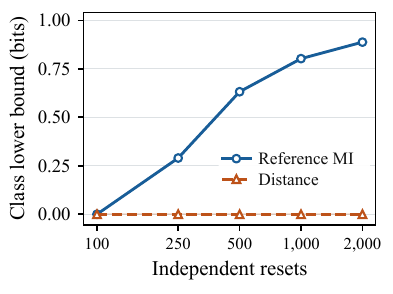}
\caption{Lower bounds on binary class information under aggregation on CINIC-10 after eight updates. Lines and shading give the mean and range over six graph--seed settings. The joint adjustment covers 1,440 comparisons across five sample sizes.}\label{fig:classsize}
\end{figure}

\noindent\textbf{Class inference.} Since a coalition may infer a label even when reconstruction fails, we evaluated binary class inference separately. Each of 2,000 independent runs per graph and seed used a uniformly sampled CINIC-10 label from $\{0,1\}$. After eight updates, the reference pair's \hyperref[app:b]{predictor} classified every run correctly under both access modes. Its log loss certified about 0.90 bits of class information at 95\% simultaneous confidence across all 288 comparisons. The prior alone certified zero bits.

For the nearest pair under aggregation, the predictor yielded a positive lower bound after one update and a zero bound after eight. Since the coalition retains its first observation, the simultaneous guarantee in Theorem~\ref{th:attribute} preserves the earlier bound. In Fig.~\ref{fig:classsize}, the eight-update bound remained zero as we increased the number of runs and adjusted jointly across sample sizes. To check whether the predictor missed information in the observations, we trained a logistic regression model on bias-gradient estimates from auxiliary data. On fresh paired runs, this model certified 0.198 bits on average, showing that the original predictor missed information in the same observations.

\subsection{Training Utility and Computational Cost}\label{fgcs:exp5}

On the CINIC-10 ring, clipping reduced mean test accuracy at epoch 100 from $35.1\%$ to $28.1\%$. Independent noise and pairwise masks, each with standard deviation $10^{-3}$, had little additional effect on accuracy. The masking experiment also included independent noise of standard deviation $10^{-4}$. To assess the privacy cost at similar test accuracies, we compared reconstruction from raw messages using 20 images per seed over eight updates from the public initialization. Independent noise reduced mean SSIM for both pairs. With masking, the nearest pair could remove both masks incident to the target, whereas the reference pair knew only one. The nearest pair achieved higher mean SSIM in all three seeds, with an average advantage of 0.22. Even at equal mask variance, the residual noise depends on which masks the observers \hyperref[eq:comm-mi]{already know}.

\Needspace*{8\baselineskip}
We measured the cost of ranking coalitions on ER graphs over five single-threaded runs. For a window of 16 updates, the median time to construct the channel and compute MI for one pair increased from 0.050~s at 50 nodes to 2.292~s at 500 nodes. Peak memory usage was 131.3~MiB. Exhaustive ranking evaluates every pair, so the number of evaluations grows quadratically with the number of eligible nodes.

\setlength{\parskip}{1pt plus 1.7pt minus .4pt}

\section{Conclusion}\label{sec:conclusion}
{\hyphenpenalty=1200
This paper shows how coalition placement and observation history jointly determine what a coalition learns from D-SGD messages. Conditional mutual information quantifies the information gained from an additional observer or communication round. By tracking the observable fraction of the target direction over time, the projection bound certified additional low-leakage windows even after first contact. Earlier observations can also suppress interference, allowing a coalition with a weaker target signal to overtake another before either can isolate the target input. Across five topology classes, the structural test established or ruled out second-round reversals in 94.3\% of the comparisons in which neither coalition could isolate the target. All decisions agreed with exact mutual information.

The same observation structure yields a criterion for isolating the initial gradient under aggregation. In CNN experiments on MNIST, CIFAR-10, and CINIC-10, coalitions selected by reference MI achieved higher mean reconstruction quality than those selected by distance. At matched distances on CINIC-10, coalitions satisfying the criterion achieved better reconstructions on average. These findings suggest that reconstruction risk depends in part on which contributions a coalition can separate from aggregated messages, a distinction that distance \mbox{alone cannot capture.}\par}

\section*{Funding}
This work was supported in part by the National Natural Science Foundation of China under Grants 62371059 and 62301622.
\section*{Data and code availability}
The data and code supporting this study, including analysis scripts, configurations, and result records, are available from the corresponding author upon request. Public dataset sources are identified in the experimental setup.
\section*{CRediT authorship contribution statement}
\textbf{Han Sun:} Conceptualization, Methodology, Software, Writing -- original draft.
\textbf{Chenyu Zhang:} Investigation, Project administration, Data curation.
\textbf{Xinchen Lyu:} Supervision, Writing -- review \& editing.
\section*{Declaration of competing interest}
The authors declare that they have no known competing financial interests or personal relationships that could have appeared to influence the work reported in this paper.

\appendix
\normalsize
\setlength{\abovedisplayskip}{7pt plus 2pt minus 2pt}
\setlength{\belowdisplayskip}{7pt plus 2pt minus 2pt}
\setlength{\belowdisplayshortskip}{4pt plus 1pt minus 1pt}
\setlength{\abovedisplayshortskip}{2pt plus 1pt minus 1pt}
\setlength{\jot}{2pt}
\setlength{\intextsep}{6pt plus 1pt minus 1pt}
\setlength{\textfloatsep}{7pt plus 1pt minus 1pt}
\setlength{\floatsep}{6pt plus 1pt minus 1pt}
\counterwithin*{table}{section}
\counterwithin*{figure}{section}
\renewcommand{\theHtable}{app.\Alph{section}.\arabic{table}}
\renewcommand{\theHfigure}{app.\Alph{section}.\arabic{figure}}
\renewcommand{\theHequation}{app.\Alph{section}.\arabic{equation}}

\section{Proofs and numerical validation}\label{app:a}
\subsection{Observation model and leakage bounds}\label{app:maps}
\paragraph{Proof of Lemma~\ref{lem:channel}}
Let $Q=\operatorname{diag}(Q_1,\ldots,Q_n)$ collect the curvatures. Substituting the quadratic gradients into D-SGD gives the transition $F_t$ and the map $J_t$ from minimizers to $w^t$.
\begin{equation}\label{eq:secret-map}
\begin{aligned}
F_t&=P_t\otimes I_d-\eta_t Q,\\
J_{t+1}&=F_tJ_t+\eta_t Q,\qquad J_0=0 .
\end{aligned}
\end{equation}
Stack $C_{A,t}J_t$ over rounds and select the columns for $B$ and $U$ to obtain $H_{B,T}$ and $H_{U,T}$. For $M_T$, propagate each perturbation from its initial coefficient $-\eta_u$ through the same transitions and observation matrices. Subtracting terms known given $K$ is reversible and preserves conditional MI.

\paragraph{Gaussian interference}
Center the observations and target conditional on $K$ and write $Y=DS+N$. If the Gaussian target $S$ and Gaussian interference $N$ are independent given $K$, with covariances $\Sigma_0$ and $R\succ0$, the entropy difference gives
\begin{equation}\label{eq:logdet}
L_{\rm comm}=\tfrac12\log_2\det\!\left(I+\Sigma_0^{1/2}D^\top R^{-1}D\Sigma_0^{1/2}\right).
\end{equation}
If $S$ and $N$ are jointly Gaussian but correlated, regress $N$ on $S$. With $\Sigma_N$ the interference covariance and $\Sigma_{NS}=\Sigma_{SN}^\top$ the cross-covariance, the effective map and residual covariance are
\begin{equation}\label{eq:residualize}
\begin{aligned}
\widehat D &= D+\Sigma_{NS}\Sigma_0^\dagger,\\
\widehat R &= \Sigma_N-\Sigma_{NS}\Sigma_0^\dagger\Sigma_{SN}.
\end{aligned}
\end{equation}
Use \eqref{eq:logdet} on the support of $\widehat R$ unless a noiseless direction reveals a nonconstant component of $S$, in which case leakage is infinite.

\paragraph{Conditional gains}
For independent interference, factor $R=\Psi\Psi^\top$ and index current and past rows by $t$ and $<t$. Subtract $W_tY_{<t}$ from $Y_t$, where $W_t=\Psi_t\Psi_{<t}^\dagger$ predicts the current noise from past noise. This gives
\begin{equation}\label{eq:noise-innovation}
\begin{aligned}
\widetilde D_t&=D_t-W_tD_{<t},\\
\widetilde\Psi_t&=\Psi_t-W_t\Psi_{<t}.
\end{aligned}
\end{equation}
The residual noise is independent of the past observations and the target. Applying \eqref{eq:logdet} with prior $\Sigma_{t-1}$, map $\widetilde D_t$ and covariance $\widetilde\Psi_t\widetilde\Psi_t^\top$ on its support yields the incremental MI in \eqref{eq:innovation-mi}.

\paragraph{Proof of Proposition~\ref{prop:strength}}
Set $\lambda_0=\lambda_{\max}(\Sigma_0)$ and $\mathcal G_T=\sum_t D_t^\top D_t$. On the noise support, $D^\top R^\dagger D\preceq\mathcal G_T/\sigma_T^2$. Sylvester's identity and determinant monotonicity give the spectral bound
\begin{equation}\label{eq:refined}
L_{\rm comm}\leq\tfrac12\log_2\det(I+\lambda_0\mathcal G_T/\sigma_T^2).
\end{equation}
For a $p$-dimensional target, let $q$ count rounds with $D_t\ne0$ and set $\beta=\max_t\|D_t\|_2^2$. Since $\mathcal G_T\preceq q\beta I$, the count bound is
\begin{equation}\label{eq:coarse}
L_{\rm comm}\leq\tfrac p2\log_2(1+\lambda_0 q\beta/\sigma_T^2).
\end{equation}
For a scalar target with independent interference, $\mathcal G_T=\sum_t b_t$ gives \eqref{eq:strength}. With correlated inputs, compute the strengths and noise floor from $\widehat D$ and $\widehat R$.

\paragraph{Reachable updates and Corollary~\ref{cor:time}}
In the scalar model with unit curvature, assume that $S=s_b$, its Gaussian perturbation vector and all remaining inputs are mutually independent given $K$. Let $\Gamma\succ0$ be the perturbation covariance over the $m_T$ reachable updates. The transcript depends on $S$ only through the corresponding values $S-\xi_b^u$. Data processing and Gaussian maximum entropy~\cite{cover2006elements} give
\begin{equation}\label{eq:source}
L_{\rm comm}\leq U_{\rm src}=\tfrac12\log_2(1+v\mathbf1^\top\Gamma^{-1}\mathbf1).
\end{equation}
If no update is reachable, leakage is zero. With fixed dynamics and access, each update incurs the same delay, so $m_T=\max\{0,T-\tau_A+1\}$. For $\Gamma=\sigma_g^2I$, the bound reduces to $\tfrac12\log_2(1+vm_T/\sigma_g^2)$. Solving for the smallest integer $T$ that permits leakage of $\ell_*$ bits gives \eqref{eq:horizon}.

Let $d_A<\infty$ be the shortest target-to-coalition distance. Suppose the edge weights and learning rate are fixed and positive, and $F$ is entrywise nonnegative. Then the signal reaches a visible neighbor after $d_A-1$ mixing steps under either permission. Repeated updates sustain its influence, so $\tau_A=d_A$ and $q_T^{\rm dir}=\max\{0,T-d_A+1\}$.

\subsection{Projection, identifiability and reversal}\label{app:projection}
\paragraph{Proof of Proposition~\ref{prop:projection}}
Let $x$ collect the honest minimizers and $Z^u=x-\xi_H^{u-1}$ their noisy values, where $\xi_H^{u-1}$ collects the honest perturbations at step $u-1$. Set $F_A=P_{HH}-\eta I$. Removing known terms and dividing by $\eta$ gives the round-$t$ observation
\[
\sum_{u=1}^t W_AF_A^{t-u}Z^u .
\]
Given $K$ and the preceding observations, these operations are reversible. Shifting $P_{HH}$ by $-\eta I$ preserves the span of the rows of $W_AP_{HH}^k$ for $0\leq k<j$. Thus the projection of $Z^u$ onto $\mathcal O_{A,T-u+1}$ determines every term involving $Z^u$ through round $T$. An observer who sees these projections separately can reconstruct the transcript, so their joint MI bounds leakage from above.

Set $\mathcal O_{A,0}=\{0\}$. The directions added at depth $j$ orthogonally to $\mathcal O_{A,j-1}$ account for a fraction $\omega_{A,j}$ of the target variance and appear in $m=T-j+1$ projections. Gaussianity and spatial isotropy make orthogonal directions independent.

Along each direction, the noise correlation matrix is $R_m=[\rho^{|k-l|}]_{k,l=1}^m$. After the first observation, subtracting $\rho$ times the preceding observation and dividing by $\sqrt{1-\rho^2}$ whitens the noise. The squared signal coefficients sum to $\mathbf1^\top R_m^{-1}\mathbf1=1+(m-1)(1-\rho)/(1+\rho)=\nu_m$. Gaussian conditioning thus removes a fraction $\nu_m/(\sigma_g^2+\nu_m)$ of the variance. Weighting the reductions by $\omega_{A,j}$ gives the projection bound. The weights vanish before contact and sum to at most one. Since $\nu_m$ increases with $m$, assigning all weight to first contact recovers the reachable-update bound for the same noise law.

\paragraph{Small-noise limit}
At horizon $t$, remove redundant rows and write the noise covariance as $\varepsilon^2R$ with $R\succ0$. After whitening by $R^{-1/2}$, denote the signal covariances before and after conditioning on $s_B$ by $C_0$ and $C_B$. For either $m\times m$ matrix $C$ of rank $r$, its positive eigenvalues give
\[
\log_2\det(C+\varepsilon^2I)=2(m-r)\log_2\varepsilon+O(1).
\]
The remainder converges as $\varepsilon\to0$. Positive definite input covariance gives $\operatorname{rank}C_0=\operatorname{rank}[H_{U,t}\ H_{B,t}]$ and $\operatorname{rank}C_B=\operatorname{rank}H_{U,t}$. The rank difference is $d_t$, so $L_A(t)=d_t\log_2(1/\varepsilon)+O(1)$. Halving $\varepsilon$ therefore adds $d_t$ bits in the limit. For $\Delta_t$ the corresponding gain is $d_t-d_{t-1}$ bits, with $d_0=0$.

\paragraph{Complementarity under aggregation}
In Fig.~\ref{fig:motif}, give edges $sa,ua,ub,sc,uc$ weight $1/6$ and assign the remaining weight to each diagonal. Under the Gaussian assumptions of Proposition~\ref{prop:projection}, let $Z_i^1$ denote node $i$'s noisy minimizer in round one. After subtracting known terms and rescaling, $a$ and $c$ each observe $Z_s^1+Z_u^1$. The pair $\{a,c\}$ therefore learns $\tfrac12\log_2(1+1/(1+2\sigma_g^2))$ bits. Observer $b$ sees $Z_u^1$, so $\{a,b\}$ can subtract it and isolate $Z_s^1$. This raises leakage to $\tfrac12\log_2(1+1/\sigma_g^2)$ bits.

\paragraph{Proof of Proposition~\ref{prop:newlocal}}
Let $c_A=1-\Var(s_b\mid K,Y_A^{0:2})$ be the fraction of target variance explained. Bounding $c_A$ suffices since $L_A(2)=f(c_A)$ with $f(c)=-\tfrac12\log_2(1-c)$ increasing.

\emph{Early coalition $E$.} Each coordinate of $Z^1$ has variance $u=1+\sigma_g^2$. The first observation reveals its projection onto the row space of $W_A$, reducing target variance by $\alpha_{A,1}/u$. For the late coalition $D$, $\alpha_{D,1}=0$, so \eqref{eq:projection} gives $c_D\leq\alpha_{D,2}/u$. Hence $\alpha_{D,2}\leq\alpha_{E,1}$ rules out reversal. For $E$, the first observation and the two-round projection bound give
\[
c_E^-=\frac{\alpha_{E,1}}{u},\qquad
c_E^+=\frac{\alpha_{E,1}\nu_2}{\sigma_g^2+\nu_2}
       +\frac{\alpha_{E,2}-\alpha_{E,1}}{u}.
\]

\emph{Late coalition $D$.} Let $F_D$ be the honest transition and $U_D$ a matrix whose rows form an orthonormal basis for the row space of $W_D$. Since $U_De_b=0$, the first observation contains no target signal. The rows of $B_D=U_DF_D(I-U_D^\top U_D)$ span the new directions in round two. For each coordinate, $h=1+\sigma_g^2\rho$ is the cross-round covariance and $\psi=u-h^2/u>0$ is the conditional variance of $Z^2$ given $Z^1$. After subtracting the prediction based on $U_DZ^1$, the second observation becomes
\[
B_DZ^1+U_D(Z^2-hZ^1/u).
\]
The two residual terms are independent. The residual has covariance $uB_DB_D^\top+\psi I$ and cross-covariance $B_De_b$ with the target. Let $\lambda_i$ and $v_i$ denote the positive eigenvalues of $B_D^\top B_D$ and their orthonormal eigenvectors. Set $a_D=\alpha_{D,2}>0$. Each weight $\pi_i=(v_i^\top e_b)^2/a_D$ measures the share of the observable target direction along $v_i$. The weights sum to one because the first row space is orthogonal to $e_b$. Thus \eqref{eq:joint-posterior} gives
\[
c_D=a_D\sum_i\frac{\pi_i}{u+\psi/\lambda_i}.
\]
Set $\kappa=\sum_i\pi_i/\lambda_i$ and $\bar\lambda=\sum_i\pi_i\lambda_i$. Jensen's inequality applied to the convex function $1/(u+\psi x)$ at $1/\lambda_i$ and the concave function $x/(ux+\psi)$ at $\lambda_i$ gives
\[
c_D^-=\frac{a_D}{u+\psi\kappa},\qquad
c_D^+=\frac{a_D}{u+\psi/\bar\lambda}.
\]
Comparing the endpoints $\underline L_A=f(c_A^-)$ and $\overline L_A=f(c_A^+)$ gives \eqref{eq:interval}.

\paragraph{Exact crossing on a path or ring}\label{app:local}
On a 20-node path or ring, set $b=10$, $E=\{0,9\}$, $D=\{8,12\}$, $\eta=0.1$ and $P=I-aL_G$ with $0<a\leq0.45$. Remove known terms, divide each aggregate by $a\eta$ and subtract $1-2a-\eta$ times the first normalized aggregate from the second.

For $E$, the observations at node 0 are independent of the target and of the two aggregates at node 9. The latter are
\[
Z_8^1+Z_{10}^1,\qquad Z_8^2+Z_{10}^2+a(Z_7^1+Z_{11}^1).
\]
Given $s_{10}$, their variances are $V=1+2\sigma_g^2$ and $V+2a^2u$, with covariance $W=1+2\sigma_g^2\rho$. Subtracting $W/V$ times the first aggregate leaves target coefficient $1-W/V$.

For $D$, the first aggregates involve $\{7,9\}$ and $\{11,13\}$. In round two, the additional terms are $a(Z_6^1+Z_{10}^1)$ and $a(Z_{10}^1+Z_{14}^1)$, respectively. Subtracting $h/u$ times each first aggregate preserves the target coefficient $a(1,1)^\top$. The residual noise covariance has diagonal $2\psi+a^2(1+2\sigma_g^2)$ and off-diagonal $a^2\sigma_g^2$.

The residual variance along each signal direction determines the effective signal-to-noise ratio $p_A=2^{2L_A(2)}-1$. We obtain
\begin{equation}\label{eq:crossing}
\begin{aligned}
p_E&=\frac1V+\frac{(1-W/V)^2}{V+2a^2u-W^2/V},\\
p_D&=\frac{2a^2}{2\psi+a^2(1+3\sigma_g^2)} .
\end{aligned}
\end{equation}
Reversal occurs exactly when $p_D>p_E$. Without noise, a change in $s_{10}$ can be offset by changing $s_8$ for $E$ or both $s_6,s_{14}$ for $D$. Thus $d_2=0$ for both pairs. As $a$ increases, $p_D$ rises and $p_E$ falls, allowing at most one crossing. For $0\leq\rho<1$, increasing $\rho$ reduces $\psi$ and raises $W$ toward $V$. Since $\partial p_E/\partial W<0$, the reversal margin $p_D-p_E$ increases.

\subsection{Numerical validation}\label{app:validation}
\paragraph{Leakage bounds}
For Fig.~\ref{fgcs:fig3}, we used 20 nodes, target 10, $\eta=0.1$ and $P=I-2aL_G/d_{\max}$. We tested $\{0,9\}$, $\{8,12\}$, $\{9,11\}$, $\{8,9\}$, $\{6,14\}$ and $\{0,1\}$ on a path, ring, star, complete graph, $4\times5$ grid and ER graph (seed zero).

For both access modes, we varied $a\in\{0.1,0.25,0.4\}$, $\sigma_g\in\{0.1,0.5\}$, $\rho\in\{0,0.5,0.9\}$ and $T\in\{1,2,4,8\}$ using the noise model of Proposition~\ref{prop:projection}. The noise floor was the square of the smallest retained singular value of the full residual factor. All four bounds held to numerical precision. On 60 additional graphs, exact MI never exceeded the projection bound by more than $10^{-8}$ bits.

\paragraph{Identifiability and sensitivity}
For noise scales $\varepsilon=2^{-k}$, $k=2,4,\ldots,10$, the final slopes of cumulative and incremental MI against $k$ matched $d_t$ and $d_t-d_{t-1}$ within $1.6\times10^{-5}$. Both a correlated prior and lazy Metropolis weights~\cite{xiao2006metropolis} changed the ordering of some coalitions.

\paragraph{Placement and timing}
In Table~\ref{tab:spreads}, grids had 4, 9 or 16 nodes and other graphs 8, 12 or 20. ER and small-world graphs used five seeds per size. For ER graphs, we set the edge probability to $\min\{4/(n-1),1\}$ and connected components deterministically. On 100-node paths and rings, we added observers by distance, breaking ties by node index.

The switching experiment used aggregate access on a 20-node ring with target 10, pair $\{8,12\}$ and $\rho=0.9$. Keeping the ring fixed for eight rounds or relabeling it after round four gave the same first contact in round two.

\begin{figure}[!t]\centering
\includegraphics[width=.69\linewidth]{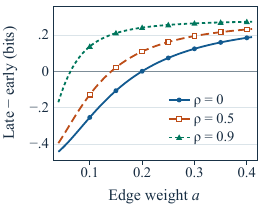}
\caption{Second-round leakage gap on paths and rings. Lines give predictions and markers give exact values. A positive gap indicates reversal.}
\label{fig:localchecks}
\end{figure}

\paragraph{Reversal checks}
In Fig.~\ref{fig:localchecks}, the critical weight fell from $0.199$ to $0.063$ as $\rho$ rose from 0 to $0.9$ at $\sigma_g=0.1$. For $a$ from $0.1$ to $0.4$ in steps of $0.05$, the predicted gap $L_D(2)-L_E(2)$ matched exact MI differences within $10^{-10}$ bits.

At $a=0.25$ and $\sigma_g=0.1$, we tested a path, a ring, a $4\times5$ grid, 30 connected ER graphs and 30 connected Watts--Strogatz graphs with initial degree four and rewiring probability $0.25$. We compared early and late pairs when neither could isolate the target by round two. The bounds resolved $94.3\%$ of comparisons without error. Exact MI revealed reversals in $15.1\%$ of the remaining cases. Comparisons can share observers.

\section{Classification risk and class information}\label{app:b}
\paragraph{Binary classification}
For the binary model in Section~\ref{sec:risk}, the natural log-likelihood ratio $2h^\top R^{-1}Y$ given $S=1$ is Gaussian with mean $2\gamma$ and variance $4\gamma$. Symmetry gives \eqref{eq:binary-error} at threshold zero with random tie breaking. Averaging the posterior log loss over a standard normal $Z_0$ gives
\[
 I(S;Y\mid K)=1-\mathbb E_{Z_0}\log_2\!\left(1+e^{-2\gamma-2\sqrt{\gamma}\,Z_0}\right).
\]
The relation between mutual information and minimum mean squared error~\cite{guo2005mmse} implies strict growth with $\gamma$ because the error is positive at every finite signal-to-noise ratio.

\paragraph{Class inference on CINIC-10}
The fixed predictor applies softmax at temperature $0.25$ to the two negated bias-gradient estimates. We clip probabilities to $[0.01,0.99]$ and use $\delta=0.05$ per family in Theorem~\ref{th:attribute}. Two graphs, three seeds, six rules, two access modes and $T\in\{1,4,8,16\}$ give 288 comparisons. Fig.~\ref{fig:classsize} covers five nested sample sizes jointly ($M=1{,}440$).

At $T=8$, we compared the fixed predictor with logistic regression trained on ten standardized bias-gradient features from 512 auxiliary resets. We tested both predictors on 2,000 fresh paired resets for the reference and nearest pairs ($M=48$).

\section{Coalition rankings and image reconstruction}\label{app:c}
\begin{table}[!t]
\centering\small\setlength{\tabcolsep}{2pt}
\caption{Agreement between Gaussian MI and reconstruction SSIM on CINIC-10 with cosine matching.}\label{tab:transfer}
\renewcommand{\arraystretch}{1.2}
\begin{tabular*}{\linewidth}{@{\extracolsep{\fill}}lcc@{}}\toprule
Comparison & Raw & Aggregate\\\midrule
Pooled Spearman correlation &0.720&0.818\\\midrule
\multicolumn{3}{@{}l}{\textbf{Pairwise ranking agreement (\%)}}\\
Matched distances &50.1&50.2\\
Matched distances and degree sum &46.9&48.4\\
Matched distances, additional images &46.6&51.2\\\bottomrule
\end{tabular*}
\end{table}

\paragraph{Ranking agreement}
Table~\ref{tab:transfer} shows a strong pooled correlation between Gaussian MI and SSIM, yet the two rankings agree only about half the time at matched distances. We pooled distinct graph--seed--pair records from seeds 0--4 for the Spearman correlations. For seeds 5--7, we compared pairs within each graph, seed and access mode, matching both observer-to-target distances. We used four images per seed with and without matching the degree sum, then repeated the distance comparison on eight additional images per seed. We excluded ties within $10^{-7}$ bits of Gaussian MI or $10^{-4}$ SSIM. Agreement is the fraction of remaining comparisons in which the pair with higher Gaussian MI also achieved higher mean SSIM.

\paragraph{First-round separation}
Under aggregation, we used the eight additional images per seed to compare the four ring pairs with observers one and two hops from the target. On each of 24 additional ER and 12 Watts--Strogatz graphs, we averaged SSIM over the same eight targets for every eligible pair. Only seven ER graphs allowed us to match distances while varying first-round separation. No pair isolated the gradient on any Watts--Strogatz graph. We averaged the SSIM differences across the seven eligible graphs and resampled graphs 10,000 times to obtain the exploratory 95\% bootstrap interval.

\section{Gradient estimation and reconstruction}\label{app:d}

\paragraph{Observation model}
We consider synchronous D-SGD with public weights and passive observers. Momentum may require additional state~\cite{lin2021momentum}. For one model coordinate, fix the observation matrix $C=C_{A,t}$. Let $E_H$ embed honest coordinates with zeros at coalition nodes. The known update $k^t$ combines coalition gradients and the opposite contributions of known incident masks. Its effect satisfies $z^{t+1}=Pz^t-\eta k^t$ with $z^0=0$. Stack $y_t=Cw^t-Cz^t-CP^tw^0$ over $t=1,\ldots,T$ into $y$.

Let $N$ map the sequence of honest gradients to the stacked observations $y$. Its block for observation $t$ and update $u-1$ is $N_{tu}=-\eta CP^{t-u}E_H$ for $1\leq u\leq t$ and zero otherwise. With $\mathbf1_T$ the all-ones vector, $\mathcal D_T=N(\mathbf1_T\otimes I_{|H|})$ maps fixed gradients to $y$. Let $e_b$ select the target in $H$. By Proposition~\ref{prop:separate}, the first observation isolates the target gradient for arbitrary unknown gradients exactly when
\begin{equation}\label{eq:struct}
e_b^\top\mathcal D_1^\dagger\mathcal D_1=e_b^\top
\quad\Longleftrightarrow\quad \alpha_{A,1}=1 .
\end{equation}
For nonzero $\eta$, $\mathcal D_1^\dagger\mathcal D_1$ projects onto the row space of $W_A$. If the projection residual has norm below $10^{-8}$, we reuse $e_b^\top\mathcal D_1^\dagger y_1$ at every horizon. Unknown perturbations remain in this estimate.

\paragraph{Estimation across rounds}
When separation fails, we combine the observations by generalized least squares. We use $Q_w=I$ in noiseless runs. For fresh independent noise and pairwise masks with respective standard deviations $\sigma_0$ and $\sigma_c$, the working covariance is $Q_w=\sigma_0^2I+\sigma_c^2 L_{G[H]}$, where $L_{G[H]}$ is the honest subgraph Laplacian. Reused masks require a joint covariance across rounds.

Let $W$ whiten the observation covariance $R_w=N(I_T\otimes Q_w)N^\top$ on its retained eigenspace. The generalized least squares weights for the target are $\beta^\top=e_b^\top(W\mathcal D_T)^\dagger W$. We retain eigenvalues above $10^{-10}$ times the largest eigenvalue of the symmetrized $R_w$, use a relative pseudoinverse cutoff of $10^{-8}$ and cast the weights to model precision.

\paragraph{Gradient estimation error}
Let $g_H^0$ collect the initial honest gradients and $g_b^0$ denote the target component. The residual $r=y-\mathcal D_Tg_H^0$ includes drift, perturbations and roundoff. Substituting into the estimate $\widehat g_b^0=\beta^\top y$ gives
\begin{equation}\label{eq:drift}
\widehat g_b^0-g_b^0=(\beta^\top\mathcal D_T-e_b^\top)g_H^0+\beta^\top r.
\end{equation}
The first term measures the error under fixed gradients. The second measures the effect of drift, perturbations and roundoff, with $|\beta^\top r|$ bounded by $\|\beta\|_2\|r\|_2$. We replayed each window in double precision with fixed and evolving gradients. We excluded ties in observability or NMSE.

\paragraph{Reconstruction protocol}
For the horizon study, we vary $T$ from one to 32 updates in powers of two. DLG optimizes pixels and soft labels jointly. For a single image with softmax cross-entropy, the unique negative classifier bias gradient identifies the label in exact arithmetic. With estimated gradients, iDLG-style inversion and cosine matching infer the label from the smallest estimated classifier bias gradient. DLG and iDLG-style inversion minimize squared gradient mismatch, while cosine matching aligns gradient directions. True-gradient controls use the same model, initial pixels, and budget as each solver. The budget covers all restarts. We keep the iterate with the lowest observable matching loss. For batches, we match images one-to-one by minimizing total squared error. In the large-batch CINIC-10 control, mean SSIM remained near $0.04$ with either estimated or true gradients.

\paragraph{Paired comparisons}
Identical pair selections share a reconstruction for each solver. The primary comparison uses cosine matching under aggregation on CINIC-10. For each image, we subtract the nearest pair's SSIM from the reference pair's SSIM and average over both graphs. We average over images within each seed and weight seeds equally. For the 95\% bootstrap interval, we resample seeds and then images within seeds. Each draw keeps the two graphs and both rules together.

\renewcommand{\bibfont}{\fontsize{10}{10.9}\selectfont\spaceskip=.25em plus .16em minus .08em\relax}
\setlength{\bibsep}{1.18pt plus .65pt minus .42pt}
\bibliographystyle{elsarticle-num}
\bibliography{references}
\flushcolsend
\end{document}